\documentclass[letterpaper]{article}
\usepackage{aaai2027}
\usepackage[hyphens]{url}
\usepackage{graphicx}
\usepackage{natbib}
\usepackage{caption}
\usepackage{amsmath,amssymb}
\usepackage{booktabs}
\usepackage{multirow}

\newif\ifarxivappendix
\arxivappendixtrue

\title{Fully Automated Text-Image Synthesis for Robust Text-Based Person Retrieval}
\author{
    Delong Liu\textsuperscript{\rm 1}\equalcontrib,
    Haiwen Li\textsuperscript{\rm 1}\equalcontrib,
    Zhaohui Hou\textsuperscript{\rm 2},
    Weishu Chen\textsuperscript{\rm 1},
    Fei Su\textsuperscript{\rm 1,3,4},
    Zhicheng Zhao\textsuperscript{\rm 1,3,4}\corresponding
}

\affiliations{
    \textsuperscript{\rm 1}School of Artificial Intelligence, Beijing University of Posts and Telecommunications\\
    \textsuperscript{\rm 2}SenseTime\\
    \textsuperscript{\rm 3}Beijing Key Laboratory of Network System and Network Culture, China\\
    \textsuperscript{\rm 4}Key Laboratory of Interactive Technology and Experience System,\\
    Ministry of Culture and Tourism, Beijing, China\\
    \{liudelong, lihaiwen, chenweishu, sufei, zhaozc\}@bupt.edu.cn,
    houzhaohui@sensetime.com
}

\begin{document}

\maketitle

\begin{abstract}
Text-based Person Retrieval (TPR) faces critical challenges in practical applications, including zero-shot adaptation, few-shot adaptation, and robustness issues. To address these challenges, we propose a Text-Image Pairs Synthesis (TIPS) framework, which is capable of generating high-fidelity and diverse pedestrian text-image pairs in various real-world scenarios. Firstly, two task-specific adaptations of a diffusion model are used to develop a Seed Person Image Generator (SPG) and an Identity Preservation Generator (IDPG), thus generating person image sets that preserve the same identity. Secondly, a general TIPS approach utilizing LLM-driven text prompt synthesis is constructed to produce person images in conjunction with SPG and IDPG. Meanwhile, a Multi-modal Large Language Model (MLLM) is employed to filter images to ensure data quality and generate diverse captions. Furthermore, a Test-Time Augmentation (TTA) strategy is introduced, which combines textual and visual features via dual-encoder inference to consistently improve performance without architectural modifications. Extensive experiments conducted on TPR datasets demonstrate consistent performance improvements of three representative TPR methods across zero-shot, few-shot, and generalization settings.
\end{abstract}

\section{Introduction}

Text-based Person Retrieval (TPR) \cite{cuhk} aims to precisely locate individuals in image galleries using natural language descriptions and addresses identity recognition challenges in vision-limited scenarios through cross-modal alignment. Although feature learning frameworks \cite{irra,rde,rasa} have advanced and improved retrieval accuracy on benchmark datasets \cite{cuhk,icfg,rstp}, two critical challenges remain unresolved: rapid adaptation to new domains and enhancing robustness in practical applications.

\begin{figure*}[t]
    \centering
    \includegraphics[width=1\textwidth]{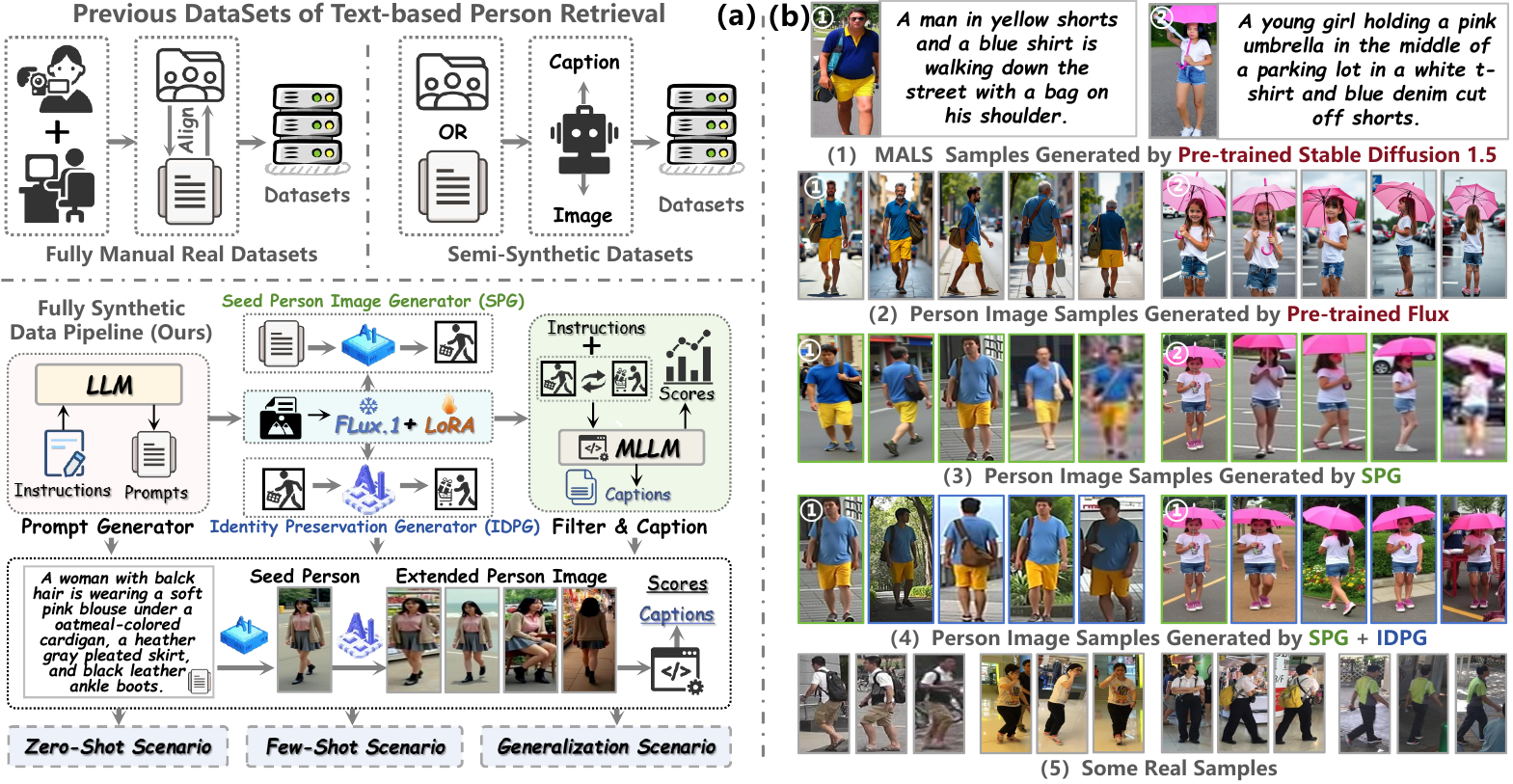}
    \caption{(a) Different from previous approaches for constructing
    text-based person retrieval datasets, we construct a brand-new fully
    automatic data synthesizing pipeline, including prompt generation,
    person image synthesis, quality filtering, and caption generation.
    Its core components are two person image generators: Seed Person Image
    Generator (SPG) for generating realistic images and Identity
    Preservation Generator (IDPG) for identity-preserving image expansion.
    (b) Comparison of person images generated by different models under
    the same prompt.}
    \label{fig1}
\end{figure*}

As shown in Fig. \ref{fig1}a, some existing methods \cite{aptm,lut,lum} have attempted data-level solutions, but fundamental limitations persist. Unlike methods relying on labor-intensive manually labeled datasets, these methods focus on automatically synthesizing large-scale datasets to enhance retrieval adaptability in novel scenarios. However, these approaches usually incorporate collected real person images into the final datasets, limiting their extensibility and scenario diversity. Meanwhile, methods that combine real texts with generative models \cite{gan, ldm} often yield low-quality outputs that are inconsistent with target distributions. Recent studies based on Stable Diffusion \cite{ldm} for dataset construction, such as MALS \cite{aptm}, suffer from poor image quality and text-image alignment. Although newer models like Flux \cite{flux} enhance generative fidelity, their emphasis on high-definition and aesthetic outputs still fails to align with the multi-resolution distributions commonly observed in real-world scenarios (see Fig. \ref{fig1}b). Additionally, these methods do not consider scenarios with limited labeled data in the target domain, thus resulting in fixed and independent data expansion processes.

To address these challenges, we first focus on the visual style of generated images and adapt a diffusion model with LoRA to generate clarity-controllable person images. Traditional few-shot multi-resolution fine-tuning often fails to achieve multi-scale generative capabilities. In comparison, our innovation lies in conditioning on image width and height parameters during fixed-resolution training, enabling dynamic control of image clarity at a fixed physical resolution during inference. Accordingly, we develop a Seed Person Image Generator (SPG), as shown in Fig. \ref{fig1}b, which accurately adjusts blur levels while maintaining batch-generation capability. Furthermore, when limited target-domain annotations are available, SPG can utilize them to generate person images that are better aligned with the target-domain distribution. However, person images generated multiple times using the same prompt, similar to the pretrained Flux, may exhibit inconsistencies in appearance and identity. To preserve person identity, we design an Identity Preservation Generator (IDPG), which leverages efficient LoRA-based fine-tuning to enhance the contextual identity-preserving capability. Consequently, IDPG expands multiple images of the same identity by taking reference images and textual variations as inputs. By combining SPG and IDPG, we can generate identity-consistent image sets solely from textual descriptions. As shown in Fig. \ref{fig1}b, this method significantly surpasses existing methods, and can be comparable to real images in terms of fidelity and diversity.

Secondly, we construct a Text-Image Pairs Synthesis (TIPS) framework that integrates a Large Language Model (LLM) \cite{qwen3} with SPG and IDPG to automatically synthesize diverse person images. Moreover, a Multimodal Large Language Model (MLLM) \cite{qwenvl} is further employed to score generated images across multiple dimensions, ensuring high-quality output. Subsequently, the MLLM generates captions for the filtered images and creates the image-text pairs needed for training. Finally, we introduce a test-time augmentation (TTA) strategy to improve retrieval accuracy by fusing text queries and synthesized visual features through dual-encoder inference without altering the TPR model architecture.

Comprehensive experiments conducted on CUHK-PEDES (CUHK) \cite{cuhk}, ICFG-PEDES (ICFG) \cite{icfg}, and RSTPReid (RSTP) \cite{rstp} datasets across zero-shot, few-shot, and generalization settings consistently demonstrate performance improvements for three representative methods \cite{irra, rde, rasa}. In low-data scenarios (as low as 1\% labeled data), the TIPS framework achieves an average relative Rank-1 gain of over 85\% over training without pre-training (Table~\ref{tab2}). Moreover, in zero-shot scenarios, it achieves comparable retrieval performance to the full LUPerson-M dataset while using one tenth as many image--text pairs (Table~\ref{tab1}). Our main contributions are summarized as follows:
\vspace{-2pt}   
\begin{itemize}
\item We introduce two task-specific generators for TPR: SPG conditions image clarity on crop dimensions, and IDPG uses a reference image and difference instructions to generate additional views of a synthetic identity.
\item By integrating LLMs, MLLMs, SPG, and IDPG, a novel TIPS framework is constructed to automate the generation of fully synthetic TPR datasets, aligning high-fidelity and diverse person images with real-world scenarios.
\item  An optional TTA strategy is introduced to enhance retrieval accuracy without requiring structural modifications.
\item Extensive experiments on three benchmark datasets demonstrate consistent and comprehensive performance improvements.
\end{itemize}
\section{Related Work}
\subsection{Text-based Person Retrieval}
Recent advances leverage vision-language pretrained (VLP) models \cite{clip,albef,blip} via two main strategies: cross-modal attention interaction \cite{rasa, mars} and cross-modal-free approaches \cite{irra, sen}. Interaction methods improve modality alignment by computing feature attention scores during inference, but increase computational complexity. Additionally, some studies aim to improve TPR methods through synthetic data. Specifically, LUPerson-T \cite{lut} and LUPerson-M \cite{lum} generate synthetic textual descriptions based on the large-scale person dataset LUPerson \cite{lup} for pre-training. In contrast, MALS \cite{aptm} directly generates person images and texts for pre-training dataset construction. However, it still requires original annotation texts to guide the diffusion models; more crucially, the generated person images exhibit low quality and identity information is lost. These approaches depend on collected pedestrian images or existing descriptions, and the availability of new views and shared identity labels varies across datasets. Moreover, they focus primarily on pre-training scenarios. In composed person retrieval, \citet{FAFA} synthesize triplets consisting of a reference image, a relative description, and a target image. Instead, we propose a fully synthetic TPR data synthesis paradigm aiming to enhance the practical utility of TPR methods across various scenarios.

\begin{figure*}[!t]
    \centering
    \includegraphics[width=1\linewidth]{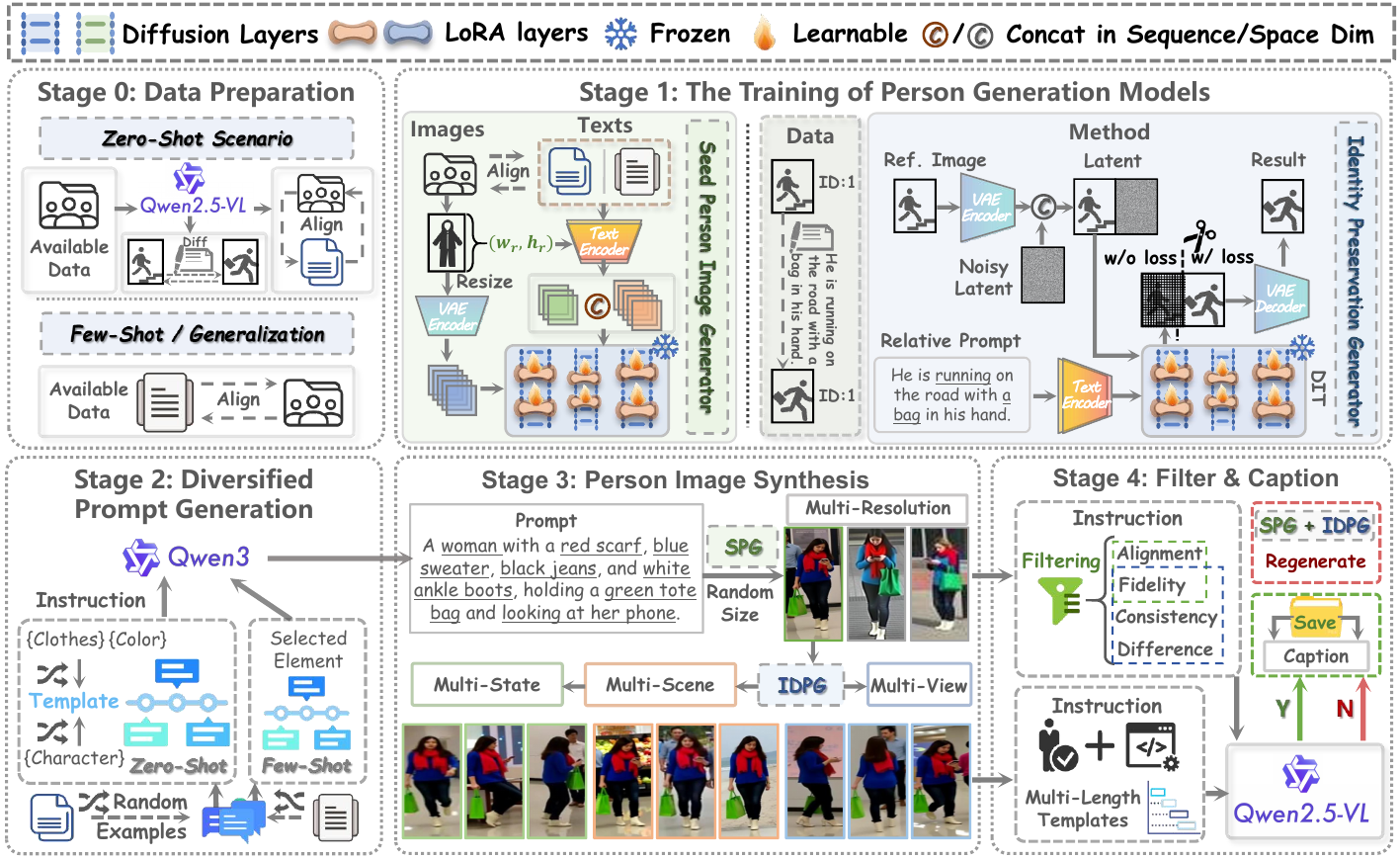}
    
    \caption{Overview of the TIPS framework pipeline with five stages. Stage 0: preparing data for different scenarios to train person-image generators, including image-text pairs for SPG and triplets for IDPG. \textbf{Stage 1}: separately training SPG and IDPG. \textbf{Stage 2}: generating diversified seed-person prompts via LLM. \textbf{Stage 3}: synthesizing seed-person images using SPG, then expanding these images using IDPG to create identity-consistent image sets. \textbf{Stage 4}: obtaining high-quality data through MLLM-based image filtering and caption generation.}
    \label{fig2}
\end{figure*}

\subsection{Diffusion Models}
Diffusion models \cite{diff1} dominate image generation tasks, including text-to-image synthesis \cite{text1,text2,text4}, image-to-image translation \cite{image1,image2,image3}, and controllable generation \cite{con1,con3,con4}. Latent diffusion models \cite{ldm} further improve text-image alignment and reduce computational costs via latent space operations. This efficiency enables parameter-efficient fine-tuning, such as LoRA \cite{lora} and Adapters \cite{adapter}, for effective domain adaptation without compromising quality. Recently, integrating diffusion models with transformer (DiT) \cite{dit} architectures has enhanced scalability, yielding advanced models like Stable Diffusion 3 \cite{sd3}, PixArt \cite{pix1}, and Flux \cite{flux}. FLUX uses flow matching \cite{fm}. Related generative models support paired-image synthesis \cite{hqedit} and reference-conditioned generation \cite{omini}. Inspired by these advancements, we propose the SPG, which efficiently embeds LoRA into Flux for high-fidelity person image generation, followed by the IDPG to ensure identity preservation.

\section{Method}
\label{sec3}
As shown in Fig. \ref{fig2}, the fully automated synthesis of TPR data consists of three interrelated components: LLM-driven text generation, person image generation, and image quality filtering with caption generation. Section \ref{sec31} details the design and training of the person image generators, SPG and IDPG. Section \ref{sec32} introduces the TIPS data synthesis framework. Additionally, an optional TTA module (see Section \ref{sec33}) is introduced during inference to integrate textual and visual cues, enhancing retrieval accuracy.

\subsection{SPG and IDPG}
\label{sec31}

\textbf{Preliminaries.} Both generators adapt FLUX, a diffusion transformer with joint attention over text and image tokens. The frozen VAE encodes the target image, whose noisy latent is denoted by $Z_{\text{tgt}}$, and the text encoder $\tau$ encodes the prompt.

\textbf{Seed Person Image Generator.} Gallery crops vary in clarity, and bucket-based training~\cite{sdxl,flux} splits scarce examples across resolutions. To address this, SPG conditions the generation on both textual descriptions and explicit resolution parameters $(w_r, h_r)$. Crucially, instead of initializing a new encoder, we reuse the pre-trained text encoder $\tau(\cdot)$ for these constraints. We formulate the resolution parameters as textual tokens $P_{\text{size}}$ (e.g., strings representing width and height) and concatenate them with the content prompt $P_{\text{txt}}$. As shown in Eq. \ref{eq:spg}, the composite condition $C_{\text{spg}}$ is derived as:

\begin{equation}
\label{eq:spg}
C_{\text{spg}} = [\tau(P_{\text{size}}) \,;\, \tau(P_{\text{txt}})]
\end{equation}
where $[\cdot \,;\, \cdot]$ denotes concatenation along the sequence dimension.{} By using $C_{\text{spg}}$ as the text condition in joint attention, SPG effectively leverages the model's pre-trained semantic space to control the apparent clarity of generated person images ($Z_{\text{tgt}}$), ensuring high-fidelity outputs even on fixed-size tensors.

\textbf{Identity Preservation Generator.} Repeated samples from a single prompt can depict different people. Following reference-conditioned generation~\cite{hqedit,omini}, IDPG takes a seed image as the identity reference and a difference instruction describing the desired change. We use a dual-latent visual input $Z$. Given a reference person image $I_{\text{ref}}$, we encode it into a reference latent $Z_{\text{ref}}$ using the fixed VAE. Instead of altering the architecture, we expand the visual context by spatially concatenating the reference and noisy target latents:
\begin{equation}
\label{eq:idpg}
Z_{\text{idpg}} = [Z_{\text{ref}} \,;\, Z_{\text{tgt}}]
\end{equation}
Consequently, the joint attention layers receive the visual input $Z = Z_{\text{idpg}}$. This allows the self-attention layers to directly attend to fine-grained identity features in $Z_{\text{ref}}$ while denoising $Z_{\text{tgt}}$.

\textbf{LoRA Fine-tuning.} To efficiently adapt to these distributions, we employ Low-Rank Adaptation (LoRA) \cite{lora}. We freeze the pre-trained weights $\mathbf{W}$ and inject trainable low-rank matrices $B$ and $A$. The forward pass is updated as $\mathbf{W'}x = (\mathbf{W} + \beta \gamma BA)x$, where $\beta$ controls adaptation strength and $\gamma$ is a learnable layer-specific scaling factor. For IDPG, the flow-matching objective \cite{fm} is calculated exclusively on the target person region, ensuring reference features act purely as stable conditions. After training, SPG generates seed images with desired distributions and adjustable clarity, which are fed into IDPG with differential prompts to generate identity-preserving images.

\subsection{The TIPS Framework}
\label{sec32}

High-quality TPR datasets are scarce yet essential, and existing synthetic methods struggle to meet practical requirements. To overcome these limitations, we propose an automated TIPS framework (illustrated in Fig. \ref{fig2}\ifarxivappendix; see Appendix~\ref{A} for details\fi), structured into three stages: S1) diversified prompt generation driven by an LLM, S2) high-quality person image synthesis, and S3) image quality filtering with caption generation.

In S1, we focus on ensuring textual diversity and domain relevance. Without target-domain data, LLM input instructions randomly combine descriptive elements from predefined lists and supplement them with three randomly selected SPG training captions, ensuring output stability and maximizing diversity. With limited target-domain data, we enhance domain consistency by extracting three sentences from available texts and recombining selected elements into stylistically coherent new sentences.

In S2, we leverage the trained SPG and IDPG to synthesize person images based on the generated prompts. Initially, SPG creates a seed person image, which, after passing quality criteria, is input to IDPG. IDPG then expands the seed image by generating additional images maintaining identity across varied perspectives, contexts, and states. This two-step generation addresses the critical issue of identity consistency while enabling extensive diversity. Importantly, the diversity of the synthesized dataset is driven by the rich semantic variations in the generated prompts rather than the small set of real images. Since LoRA fine-tuning preserves the pre-trained base model's generalization capabilities, the generators successfully translate diverse textual descriptions into varied visual content while maintaining the learned surveillance style.

The final stage (S3) ensures high data quality and textual alignment. All generated images undergo rigorous MLLM quality evaluation. Seed images are assessed for prompt-image alignment and overall naturalness, regenerating those that fail. IDPG-generated images are further evaluated for identity and outfit consistency with the seed image, alongside required attribute variations. Subsequently, retained images receive diverse textual descriptions through the MLLM, utilizing varied long and short sentence templates to enrich caption style and ensure stability.

\subsection{Test-Time Augmentation}  
\label{sec33}

\begin{figure}[!t]
    \centering
    \includegraphics[width=1\linewidth]{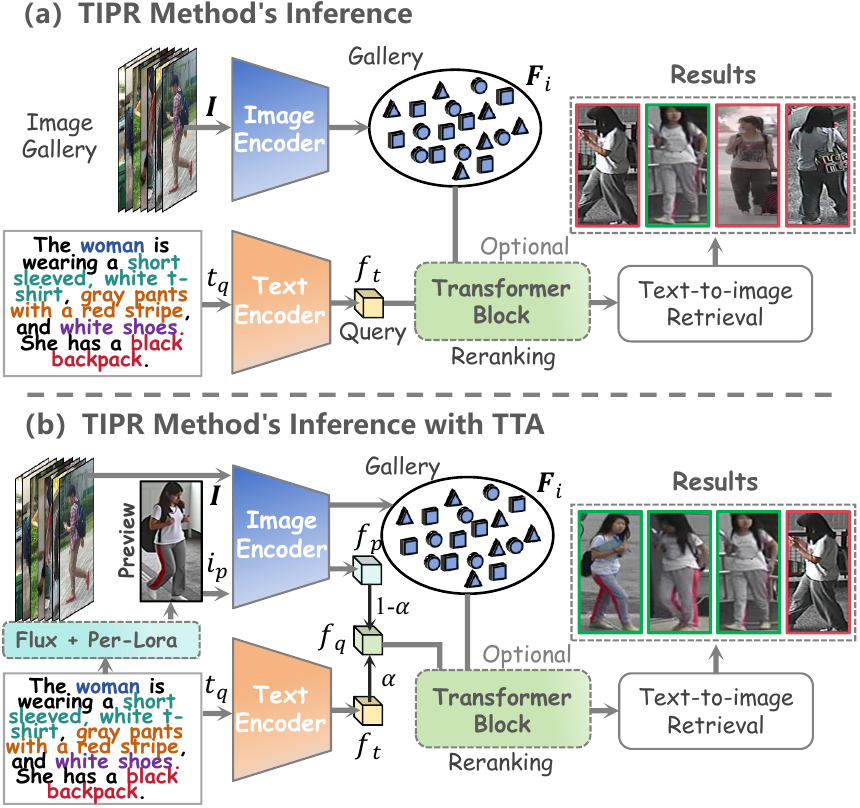}
    
    \caption{Inference pipelines (a) without and (b) with TTA.}
    \label{fig3}
\end{figure}

Achieving robust TPR requires addressing challenges through both data-driven training enhancements and inference optimization. Complementing the TIPS framework, we introduce a general-purpose TTA strategy leveraging the generative priors of SPG to bridge the cross-modal gap during testing. 

SPG enables TTA by synthesizing candidate images from text queries. Conventional TPR methods employ dual encoders trained with identity-aware contrastive loss \cite{cmpm, irra} to optimize cross-modal alignment and intra-modal consistency. As shown in Fig. \ref{fig3}a, standard TPR inference processes a query text \( t_q \) and gallery images \(\mathbf{I} = (i_1, \ldots, i_N)\) through dual encoders to extract text features \( f_t \) and image features \(\mathbf{F}_i = (f_{i1}, \ldots, f_{iN})\). Global representations \({f_t^g}\) (text) and \(\mathbf{F_i^g} = ({f_{i1}^g}, \ldots, {f_{iN}^g})\) (images) compute similarity scores:
\begin{equation}
S_j = \frac{{f_t^g} \cdot {f_{ij}^g}}{\left\lVert {f_t^g} \right\rVert \left\lVert {f_{ij}^g} \right\rVert}, \quad j = 1,\ldots,N.
\end{equation}

To refine initial rankings, some methods \cite{rasa, aptm} apply transformer-based reranking to obtain top-K candidates. However, these methods fail to fully utilize intra-modal consistency during inference. To alleviate this, we design a feature fusion method via a TTA strategy. As shown in Fig. \ref{fig3}b, our TTA extension includes three phases: 1) Generate a preview image \( i_p \) from \( t_q \) using SPG; 2) Extract \( i_p \)'s visual feature \({f_p^g}\) and compute a hybrid query:
\begin{equation}
{f_q^g} = \alpha {f_t^g} + (1-\alpha) {f_p^g},
\end{equation}
where $\alpha \in [0,1]$ is the weight assigned to the text feature (larger values reduce the contribution of \(i_p\)); 3) Recompute similarities using \({f_q^g}\), and optionally rerank to update top-K candidates. This method enhances intra-modal consistency by leveraging the dual encoders' latent alignment from contrastive training without architectural changes, effectively balancing cross-modal matching and visual consistency for robust performance.

\section{Experiments}  
\subsection{Experimental Settings}  
\label{4.1}

\begin{table}[!t]
\centering
\small
\setlength{\tabcolsep}{1.2pt}
\begin{tabular}{@{}c|c|c|cc|cc|cc@{}}
\toprule
\multirow{2}{*}{\textbf{Method}} & \multirow{2}{*}{\textbf{\shortstack{Pre-training \\ Data}}} & \multirow{2}{*}{\textbf{Scale}}
& \multicolumn{2}{c|}{\textbf{CUHK}} 
& \multicolumn{2}{c|}{\textbf{ICFG}} 
& \multicolumn{2}{c}{\textbf{RSTP}} \\
\cmidrule{4-9}
&  &  & R@1 & mAP & R@1 & mAP & R@1 & mAP \\
\midrule
CLIP & – & – 
& 12.65 & 11.15
&  6.67 &  2.51
& 13.45 & 10.31 \\
\midrule
\multirow{6}{*}{IRRA} & MALS & 1.5M
& 19.21 & 18.72
&  7.88 &  3.49
& 22.50 & 16.94 \\ \cmidrule{2-9}
& \multirow{2}{*}{LUperson-T} & 400K
& 20.06 & 19.24
& 10.46 &  4.11
& 22.10 & 16.79 \\
& & 1M
& 22.03 & 21.64
& 12.31 &  4.98
& 22.95 & 17.23 \\ \cmidrule{2-9}
& \multirow{2}{*}{LUperson-M} & 400K
& 48.07 & 44.12
& 27.35 & 13.95
& 42.95 & 32.46 \\
& & 4M
& \textbf{53.23} & 47.66
& \textbf{33.27} & \textbf{17.33}
& 48.50 & 38.96 \\ \cmidrule{2-9}
& \textbf{Ours} & 400K
& 52.89 & \textbf{47.81}
& 33.16 & 17.15
& \textbf{48.65} & \textbf{39.04} \\
\midrule
\multirow{6}{*}{RaSa} & MALS & 1.5M
& 21.66 & 21.02
&  9.72 &  3.95
& 26.20 & 20.39 \\ \cmidrule{2-9}
& \multirow{2}{*}{LUperson-T} & 400K
& 22.41 & 21.49
& 12.22 &  5.80
& 25.65 & 20.17 \\
& & 1M
& 24.33 & 23.79
& 14.04 &  6.59
& 26.40 & 20.46 \\ \cmidrule{2-9}
& \multirow{2}{*}{LUperson-M} & 400K
& 50.72 & 46.67
& 29.34 & 15.86
& 46.95 & 36.29 \\
& & 4M
& \textbf{55.73} & \textbf{50.06}
& \textbf{35.15} & 19.13
& 52.25 & 41.56 \\ \cmidrule{2-9}
& \textbf{Ours} & 400K
& 55.44 & 49.89
& 35.07 & \textbf{19.27}
& \textbf{52.50} & \textbf{41.61} \\
\bottomrule
\end{tabular}
\caption{Zero-shot retrieval performance of different methods under various pre-training data configurations.}
\label{tab1}
\end{table}

\textbf{Implementation Details.}
We evaluate three TPR settings: (i) zero-shot---training exclusively on synthesized data without target-domain samples; (ii) few-shot---utilizing a minimal labeled target set; and (iii) cross-domain generalization---using annotations from a different domain. 

For zero-shot evaluation, we uniformly sample 100 IDs from five datasets (CUHK03 \cite{cuhk03}, CUHK02 \cite{cuhk02}, Market-1501 \cite{market}, MSMT17 \cite{msmt}, and VIPER \cite{viper}), after excluding source identities matched to the TPR benchmarks. We randomly select three images per ID (300 total). The MLLM generates two distinct captions per image to train the SPG, while different images of the same ID and their differential captions train the IDPG. (When available, provided image-text pairs directly train the SPG.)

We use two H800 GPUs, Qwen3-32B \cite{qwen3}, and Qwen2.5-VL-32B \cite{qwenvl}. Both generators adapt FLUX.1-dev \cite{flux} with rank-32 LoRA on a fixed $192\times384$ grid. We train for 20{,}000 steps with AdamW~\cite{adamW} (learning rate $10^{-5}$, 10 warmup steps, weight decay 0.01), using one sample per GPU and accumulating gradients over two steps. We randomly drop the size condition for SPG (20\%) and the difference instruction for IDPG (10\%).

SPG generates 40{,}000 seeds, one per size-conditioned prompt (28 sampling steps). IDPG adds four views per seed using random difference prompts. The MLLM requires at least 9/10 for fidelity and for prompt alignment (seeds) or identity and outfit consistency (expanded views). Expanded views must also differ visibly from the seed (pass/fail). Failed images are regenerated. All five views share one synthetic ID for retrieval training. The MLLM captions each retained view twice using randomized templates, yielding 40{,}000 IDs, 200{,}000 images, and 400{,}000 pairs per experiment.

For evaluation, three representative methods (IRRA \cite{irra}, RDE \cite{rde}, RaSa \cite{rasa}) are benchmarked on the CUHK, ICFG, and RSTP datasets following their original configurations. Few-shot training involves synthetic data pre-training, followed by real data fine-tuning with halved epochs and learning rates. For TTA, the hybrid query weight is $\alpha = 0.6$.

\textbf{Evaluation Metrics.}
Retrieval performance is evaluated via Rank-$k$ (R@$k$) accuracy and mean Average Precision (mAP). Specifically, R@$k$ indicates the proportion of queries with correct top-$k$ matches, and mAP averages precision across all queries. Fréchet Inception Distance (FID) \cite{fid} measures distributional similarity between training and testing images.

\subsection{Quantitative Results}
\label{sec42}
In this section, we comprehensively evaluate the proposed framework’s capability in addressing realistic TPR applications through three simulated settings, and validate the effectiveness of the proposed TTA.

\begin{table}[!t]
\small
\setlength{\tabcolsep}{2.0pt}
\centering
\begin{tabular}{@{}c|c|cc|cc|cc@{}}
\toprule
                 & \multirow{2}{*}{\textbf{\shortstack{Pre-training \\ Data}}}
                 & \multicolumn{2}{c|}{\textbf{CUHK}} 
                 & \multicolumn{2}{c|}{\textbf{ICFG}} 
                 & \multicolumn{2}{c}{\textbf{RSTP}} \\
\cmidrule{3-8}
                 &                    
                 & R@1 & mAP 
                 & R@1 & mAP 
                 & R@1 & mAP \\ 
\midrule
\multirow{4}{*}{\rotatebox[origin=c]{90}{IRRA}}
  & –      
  & 34.44 & 32.57 
  & 19.73 & 10.20 
  & 30.70 & 24.65 \\
  
  & MALS
  & 38.61 & 35.66 
  & 22.18 & 12.27 
  & 34.70 & 27.16 \\

  & LUperson-M 
  & 53.84 & 47.92 
  & 39.78 & 21.24 
  & 50.90 & 39.50 \\

  & \textbf{Ours}  
  & \textbf{55.73} & \textbf{49.72}
  & \textbf{45.94} & \textbf{24.75}
  & \textbf{54.30} & \textbf{42.00} \\
\midrule
\multirow{4}{*}{\rotatebox[origin=c]{90}{RDE}}
  & –      
  & 34.73 & 32.89 
  & 19.12 & 10.61 
  & 30.40 & 23.41 \\
  
  & MALS
  & 39.38 & 36.27 
  & 23.56 & 12.53 
  & 35.80 & 29.90 \\

  & LUperson-M
  & 55.70 & 49.67 
  & 41.96 & 22.69 
  & 52.40 & 39.91 \\

  & \textbf{Ours}  
  & \textbf{58.90} & \textbf{52.62}
  & \textbf{47.15} & \textbf{25.77}
  & \textbf{56.85} & \textbf{41.45} \\
\midrule
\multirow{4}{*}{\rotatebox[origin=c]{90}{RaSa}}
  & –      
  & 45.92 & 38.54 
  & 21.16 &  5.21 
  & 38.85 & 24.27 \\
  
  & MALS
  & 47.43 & 42.44 
  & 24.19 & 12.94 
  & 41.20 & 32.98 \\

  & LUperson-M
  & 57.50 & 51.02 
  & 42.97 & 22.19 
  & 56.05 & 44.41 \\

  & \textbf{Ours}  
  & \textbf{60.95} & \textbf{53.89}
  & \textbf{49.11} & \textbf{26.67}
  & \textbf{61.25} & \textbf{48.24} \\
\bottomrule
\end{tabular}
\caption{Few-shot retrieval performance of different methods under various pre-training data configurations.}
\label{tab2}
\end{table}

\begin{table}[!t]
\small
\setlength{\tabcolsep}{1.7pt}
\centering

\begin{tabular}{@{}c|c|cc|cc|cc@{}}
\toprule
 &  & \multicolumn{6}{c}{\textbf{Target}} \\ \cmidrule{3-8}
 &  & \multicolumn{2}{c|}{\textbf{CUHK}} & \multicolumn{2}{c|}{\textbf{ICFG}} & \multicolumn{2}{c}{\textbf{RSTP}} \\
\multirow{-3}{*}{\textbf{\shortstack{Training \\ Data}}} & \multirow{-3}{*}{\textbf{Source}} & R@1 & mAP & R@1 & mAP & R@1 & mAP \\
\midrule
\multirow{3}{*}{Raw}
  & CUHK & 73.42 & 65.97 & 42.42 & 21.77 & 53.30 & 39.64 \\
  & ICFG & 33.46 & 31.56 & 63.45 & 38.04 & 45.30 & 36.83 \\
  & RSTP & 32.80 & 30.29 & 32.30 & 20.54 & 60.40 & 48.11 \\
\midrule
\multirow{3}{*}{\textbf{Ours}}
  & CUHK & \textbf{75.80} & \textbf{68.55} & 47.80 & 25.60 & 57.85 & 42.89 \\
  & ICFG & 47.17 & 42.73 & \textbf{65.98} & \textbf{40.16} & 53.70 & 41.08 \\
  & RSTP & 45.83 & 42.09 & 45.51 & 27.74 & \textbf{64.90} & \textbf{50.32} \\
\bottomrule
\end{tabular}
\caption{Retrieval performance using different source and target domain data before and after data expansion.}
\label{tab3}
\end{table}

\textbf{Zero-shot Scenario.}
In the zero-shot scenario, we select IRRA (without reranking) and RaSa (with reranking) as baselines. By default, no target-domain data is used. Each model is trained using data expanded by the TIPS framework and directly evaluated on all three test sets. Performance results in Table \ref{tab1} demonstrate consistent trends for both methods. Compared with models like CLIP, which lack pedestrian pretraining, our pretrained models exhibit significant improvements. To illustrate the high quality of TIPS-generated data, we also compare it against the synthetic pedestrian dataset MALS \cite{aptm} and the real-image-based synthetic datasets LUperson-T \cite{lut} and LUperson-M \cite{lum}. MALS yields the poorest results due to low-quality synthetic images and a lack of consideration for diverse resolutions and identity characteristics. For LUperson-T and LUperson-M, limited variation in same-identity images sourced from the same video significantly hampers their performance relative to our method at an equal scale. Even when training with the complete dataset, our method achieves comparable performance to the best LUperson-M model while using only 10\% of the data volume.

\textbf{Few-shot Scenario.}
We simulate scenarios with limited annotations by subsampling 1\% of training IDs from the full datasets to validate TIPS framework effectiveness under extremely limited samples. Each experiment group utilizes identical subsampled data to ensure fair comparison. Table \ref{tab2} summarizes results for three methods across three datasets, demonstrating that TIPS-expanded data achieves the best few-shot performance. Compared with non-pretrained baselines, the Rank-1 accuracy of the IRRA, RDE, and RaSa methods improves by an average of 90.51\%, 101.07\%, and 74.16\%, respectively, reaching practical usability. Compared to other full-scale pretrained datasets, the TIPS framework achieves the highest performance using the least data. These results indicate that the proposed SPG ensures the generated TPR data aligns well with the target domain distribution, yielding optimal performance. This holds substantial practical value, as annotating just 1\% of the data (e.g., 31 IDs for ICFG, 37 IDs for RSTP) is easily achievable in real-world applications.

\begin{table}[!t]
\small
\setlength{\tabcolsep}{1.7pt}
\centering
\begin{tabular}{@{}c|cc|cc|cc|cc@{}}
\toprule
                & \multicolumn{2}{c|}{\textbf{Setting}}       
                & \multicolumn{2}{c|}{\textbf{CUHK}} 
                & \multicolumn{2}{c|}{\textbf{ICFG}} 
                & \multicolumn{2}{c}{\textbf{RSTP}}     \\
\cmidrule{2-9}
                & Data & TTA                      
                & R@1  & mAP                     
                & R@1  & mAP                     
                & R@1  & mAP                      \\
\midrule
\multirow{4}{*}{\rotatebox[origin=c]{90}{IRRA}}
  &          &          & 34.44 & 32.57 & 19.73 & 10.20 & 30.70 & 24.65 \\
  &          & \checkmark & 41.78 & 38.01 & 27.75 & 13.17 & 36.55 & 28.51 \\
  & \checkmark &          & 55.73 & 49.72 & 45.94 & 24.75 & 54.30 & 42.00 \\
  & \checkmark & \checkmark 
      & \textbf{57.93} & \textbf{51.54} 
      & \textbf{48.17} & \textbf{26.06} 
      & \textbf{56.40} & \textbf{43.61} \\
\midrule
\multirow{4}{*}{\rotatebox[origin=c]{90}{RaSa}}
  &          &          & 45.92 & 38.54 & 21.16 &  5.21 & 38.85 & 24.27 \\
  &          & \checkmark & 50.13 & 45.44 & 28.64 & 13.42 & 44.30 & 35.83 \\
  & \checkmark &          & 60.95 & 53.89 & 49.11 & 26.67 & 61.25 & 48.24 \\
  & \checkmark & \checkmark 
      & \textbf{63.01} & \textbf{55.64} 
      & \textbf{50.84} & \textbf{28.15} 
      & \textbf{62.40} & \textbf{49.72} \\
\bottomrule
\end{tabular}
\caption{Performance with and without data expansion (Data) and TTA. A $\checkmark$ indicates the component is enabled.}
\label{tab4}
\end{table}

\textbf{Generalization Scenario.}
\label{sec422}
Diversified training data generally enhances model robustness by improving feature learning and out-of-distribution handling. Our framework achieves this by providing controllable diversity through high-quality synthetic samples. For instance, employing IRRA as the TPR baseline and training on the complete source-domain dataset, cross-domain evaluations (Table \ref{tab3}) demonstrate that our expanded data significantly boosts performance across all experiments. Furthermore, even when utilizing the full dataset, expanded training improves non-cross-domain performance by an average Rank-1 increase of 3.14 percentage points. These improvements are even more pronounced in cross-domain settings, achieving an average Rank-1 increase of 9.71 percentage points.

\textbf{Effectiveness of TTA.}
\label{sec423}
To validate the proposed TTA strategy, we conduct experiments using IRRA and RaSa under identical few-shot settings (Table \ref{tab4}). The results show that TTA improves retrieval performance across various configurations without architectural modifications. Notably, combining this optional plug-and-play module with data expansion yields optimal performance gains. Compared with using neither component, data expansion and TTA together improve Rank-1 by 23.49, 28.44, and 25.70 percentage points for IRRA on CUHK, ICFG, and RSTP, respectively. For RaSa, the corresponding combined gains are 17.09, 29.68, and 23.55 points. With expansion held fixed, adding TTA alone improves IRRA Rank-1 by 2.20, 2.23, and 2.10 points on these datasets. Generating a preview takes 2.75\,s per query. The 1.22\% RaSa overhead measures retrieval with cached previews on CUHK (510.37 to 516.61\,s for 6{,}156 queries). Adding generation to the amortized retrieval time gives an estimated 2.83\,s per uncached query. For deployments requiring maximal inference efficiency, TTA can be readily disabled.

\subsection{Qualitative Results}
\begin{figure}[!t]
    \centering
    \includegraphics[width=1\linewidth]{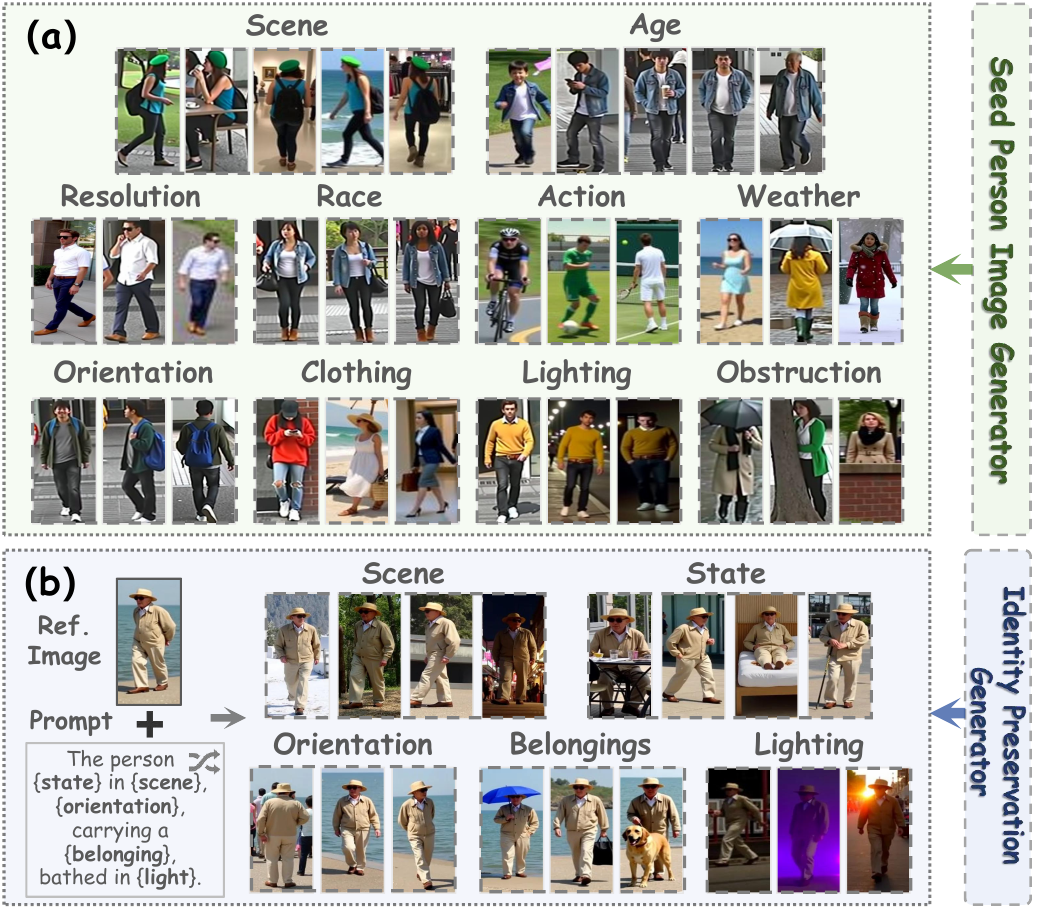}
    
    \caption{Zero-shot generation capability visualization.}
    \label{fig4}
\end{figure}

The substantial performance improvements in Section \ref{sec42} are largely attributed to the robust person-image generation capabilities of SPG and IDPG. Through efficient LoRA-based fine-tuning, both generators acquire strong zero-shot capabilities while seamlessly adapting to pedestrian surveillance styles. As illustrated in Fig. \ref{fig4}, utilizing diverse text prompts enables SPG to generate highly realistic person images. Regarding environmental contexts---such as varying weather and complex lighting---the synthesized data often surpasses the diversity of existing manually annotated datasets. Coupled with IDPG, the framework generates multiple identity-consistent images across different states. Ultimately, by integrating tailored LLM instructions with MLLM-based filtering and captioning, the TIPS framework fully automates high-fidelity training data production, driving the observed retrieval enhancements.

\begin{table}[!t]
\small
\setlength{\tabcolsep}{1.8pt}
\centering
\begin{tabular}{@{}c|c|c|cccc@{}}
\toprule
\textbf{No.} & \textbf{Pre-training Data} & \textbf{FID $\downarrow$} & R@1 & R@5 & R@10 & mAP \\
\midrule
1 & --              & --      & 34.44 & 58.35 & 68.41 & 32.57 \\
2 & MALS            & 105.69  & 38.61 & 61.62 & 72.30 & 35.66 \\
3 & Pre-trained FLux& 116.74  & 42.40 & 65.51 & 75.18 & 39.04 \\
4 & LUperson-M      & 82.64   & 53.84 & 72.96 & 80.21 & 47.92 \\
5 & SPG             & \textbf{66.82}   & 54.29 & 73.64 & 80.93 & 48.37 \\
6 & \textbf{SPG+IDPG} & 68.07 & \textbf{55.73} & \textbf{75.04} & \textbf{82.84} & \textbf{49.72} \\
\bottomrule
\end{tabular}
\caption{Performance with different pre-training data.}
\label{tab5}
\end{table}

\subsection{Ablation Studies}   
\textbf{Impact of Image Distribution.}
Under the few-shot scenario, we employ IRRA on the CUHK dataset as the benchmark and compare six pre-training data configurations to analyze how distribution alignment influences retrieval performance: 1) no pre-training, 2) MALS dataset, 3) data generated by pretrained Flux, 4) LUPerson-M dataset, 5) data generated by SPG, and 6) data generated jointly by SPG and IDPG. Among these, configurations No. 2, No. 5, and No. 6 contain equal image counts; No. 2 and No. 5 cannot preserve identity, and thus each image is generated from a distinct prompt. Table \ref{tab5} reveals three key insights. First, provided image-text alignment is ensured, each pre-training configuration tested here improves retrieval performance in this low-data setting. Second, comparing No. 2 through No. 5 shows that, given high-quality generated pairs, closer alignment with the target-domain image distribution can accompany higher retrieval performance. FID alone does not explain the ordering: configuration No. 6 has a slightly higher FID than No. 5 but a higher Rank-1 score.\ifarxivappendix{} Appendix~\ref{B} discusses distribution matching as a design motivation.\fi Since the SPG accurately simulates the target-domain data distribution with limited samples, its performance even surpasses that of the larger-scale, real-image-based LUPerson-M dataset. Finally, comparing No. 5 and No. 6 demonstrates the clear effectiveness of incorporating identity-preserving generation\ifarxivappendix{} (for more ablation studies, see Appendix~\ref{D1})\fi.

\section{Conclusion}
In this paper, we propose the TIPS framework, an automated pipeline synthesizing high-quality text-image pairs to address core TPR challenges, particularly zero-shot adaptation, few-shot adaptation, and model robustness. At its core, two parameter-efficient generators, SPG and IDPG, create realistic, identity-consistent pedestrian images using minimal domain-specific data. Coupled with effective LLM-driven prompts and MLLM-based quality filtering, TIPS substantially enhances retrieval performance across various scenarios. Furthermore, the proposed TTA strategy improves inference retrieval accuracy without architectural modifications. Extensive experiments on multiple benchmarks confirm the superiority, robustness, and practical applicability of TIPS.


\bibliography{aaai2027}

@inproceedings{irra,
  title={Cross-modal implicit relation reasoning and aligning for text-to-image person retrieval},
  author={Jiang, Ding and Ye, Mang},
  booktitle={Proceedings of the IEEE/CVF Conference on Computer Vision and Pattern Recognition},
  pages={2787--2797},
  year={2023}
}

@inproceedings{rde,
  title={Noisy-correspondence learning for text-to-image person re-identification},
  author={Qin, Yang and Chen, Yingke and Peng, Dezhong and Peng, Xi and Zhou, Joey Tianyi and Hu, Peng},
  booktitle={Proceedings of the IEEE/CVF Conference on Computer Vision and Pattern Recognition},
  pages={27197--27206},
  year={2024}
}

@inproceedings{rasa,
  title={RaSa: relation and sensitivity aware representation learning for text-based person search},
  author={Bai, Yang and Cao, Min and Gao, Daming and Cao, Ziqiang and Chen, Chen and Fan, Zhenfeng and Nie, Liqiang and Zhang, Min},
  booktitle={Proceedings of the Thirty-Second International Joint Conference on Artificial Intelligence},
  pages={555--563},
  year={2023}
}

@inproceedings{cuhk,
  title={Person search with natural language description},
  author={Li, Shuang and Xiao, Tong and Li, Hongsheng and Zhou, Bolei and Yue, Dayu and Wang, Xiaogang},
  booktitle={Proceedings of the IEEE conference on computer vision and pattern recognition},
  pages={1970--1979},
  year={2017}
}

@article{icfg,
  title={Semantically self-aligned network for text-to-image part-aware person re-identification},
  author={Ding, Zefeng and Ding, Changxing and Shao, Zhiyin and Tao, Dacheng},
  journal={arXiv preprint arXiv:2107.12666},
  year={2021}
}

@inproceedings{rstp,
  title={Dssl: Deep surroundings-person separation learning for text-based person retrieval},
  author={Zhu, Aichun and Wang, Zijie and Li, Yifeng and Wan, Xili and Jin, Jing and Wang, Tian and Hu, Fangqiang and Hua, Gang},
  booktitle={Proceedings of the 29th ACM international conference on multimedia},
  pages={209--217},
  year={2021}
}

@inproceedings{ldm,
  title={High-resolution image synthesis with latent diffusion models},
  author={Rombach, Robin and Blattmann, Andreas and Lorenz, Dominik and Esser, Patrick and Ommer, Bj{\"o}rn},
  booktitle={Proceedings of the IEEE/CVF conference on computer vision and pattern recognition},
  pages={10684--10695},
  year={2022}
}

@inproceedings{aptm,
  title={Towards unified text-based person retrieval: A large-scale multi-attribute and language search benchmark},
  author={Yang, Shuyu and Zhou, Yinan and Zheng, Zhedong and Wang, Yaxiong and Zhu, Li and Wu, Yujiao},
  booktitle={Proceedings of the 31st ACM International Conference on Multimedia},
  pages={4492--4501},
  year={2023}
}

@article{gan,
  title={Generative adversarial networks},
  author={Goodfellow, Ian and Pouget-Abadie, Jean and Mirza, Mehdi and Xu, Bing and Warde-Farley, David and Ozair, Sherjil and Courville, Aaron and Bengio, Yoshua},
  journal={Communications of the ACM},
  volume={63},
  number={11},
  pages={139--144},
  year={2020},
  publisher={ACM New York, NY, USA}
}

@misc{flux,
  author       = {Black Forest Labs},
  title        = {Flux: Official inference repository for flux.1 models},
  year         = {2024},
  note         = {Accessed: 2024-11-12},
  howpublished = {\url{https://github.com/black-forest-labs/flux}}
}

@inproceedings{lut,
  title={Unified pre-training with pseudo texts for text-to-image person re-identification},
  author={Shao, Zhiyin and Zhang, Xinyu and Ding, Changxing and Wang, Jian and Wang, Jingdong},
  booktitle={Proceedings of the IEEE/CVF international conference on computer vision},
  pages={11174--11184},
  year={2023}
}

@inproceedings{lum,
  title={Harnessing the power of mllms for transferable text-to-image person reid},
  author={Tan, Wentan and Ding, Changxing and Jiang, Jiayu and Wang, Fei and Zhan, Yibing and Tao, Dapeng},
  booktitle={Proceedings of the IEEE/CVF Conference on Computer Vision and Pattern Recognition},
  pages={17127--17137},
  year={2024}
}

@inproceedings{sdxl,
  title={Scalable diffusion models with transformers},
  author={Peebles, William and Xie, Saining},
  booktitle={Proceedings of the IEEE/CVF international conference on computer vision},
  pages={4195--4205},
  year={2023}
}

@inproceedings{blip,
  title={Blip: Bootstrapping language-image pre-training for unified vision-language understanding and generation},
  author={Li, Junnan and Li, Dongxu and Xiong, Caiming and Hoi, Steven},
  booktitle={International Conference on Machine Learning},
  pages={12888--12900},
  year={2022},
  organization={PMLR}
}

@article{albef,
  title={Align before fuse: Vision and language representation learning with momentum distillation},
  author={Li, Junnan and Selvaraju, Ramprasaath and Gotmare, Akhilesh and Joty, Shafiq and Xiong, Caiming and Hoi, Steven Chu Hong},
  journal={Advances in neural information processing systems},
  volume={34},
  pages={9694--9705},
  year={2021}
}

@inproceedings{clip,
  title={Learning transferable visual models from natural language supervision},
  author={Radford, Alec and Kim, Jong Wook and Hallacy, Chris and Ramesh, Aditya and Goh, Gabriel and Agarwal, Sandhini and Sastry, Girish and Askell, Amanda and Mishkin, Pamela and Clark, Jack and others},
  booktitle={International conference on machine learning},
  pages={8748--8763},
  year={2021},
  organization={PMLR}
}

@article{sen,
title = {Text-guided Image Restoration and Semantic Enhancement for Text-to-Image Person Retrieval},
journal = {Neural Networks},
volume = {184},
pages = {107028},
year = {2025},
issn = {0893-6080},
doi = {https://doi.org/10.1016/j.neunet.2024.107028},
url = {https://www.sciencedirect.com/science/article/pii/S0893608024009572},
author = {Delong Liu and Haiwen Li and Zhicheng Zhao and Yuan Dong}
}

@article{mars,
  title={MARS: Paying more attention to visual attributes for text-based person search},
  author={Ergasti, Alex and Fontanini, Tomaso and Ferrari, Claudio and Bertozzi, Massimo and Prati, Andrea},
  journal={arXiv preprint arXiv:2407.04287},
  year={2024}
}

@article{diff1,
  title={Denoising diffusion probabilistic models},
  author={Ho, Jonathan and Jain, Ajay and Abbeel, Pieter},
  journal={Advances in neural information processing systems},
  volume={33},
  pages={6840--6851},
  year={2020}
}

@inproceedings{sd3,
  title={Scaling rectified flow transformers for high-resolution image synthesis},
  author={Esser, Patrick and Kulal, Sumith and Blattmann, Andreas and Entezari, Rahim and M{\"u}ller, Jonas and Saini, Harry and Levi, Yam and Lorenz, Dominik and Sauer, Axel and Boesel, Frederic and others},
  booktitle={Forty-first international conference on machine learning},
  year={2024}
}

@inproceedings{pix1,
  title={PixArt-$\alpha$: Fast Training of Diffusion Transformer for Photorealistic Text-to-Image Synthesis},
  author={Chen, Junsong and Yu, Jincheng and Ge, Chongjian and Yao, Lewei and Xie, Enze and Wang, Zhongdao and Kwok, James T and Luo, Ping and Lu, Huchuan and Li, Zhenguo},
  booktitle={ICLR},
  year={2024}
}

@inproceedings{dit,
  title={Scalable diffusion models with transformers},
  author={Peebles, William and Xie, Saining},
  booktitle={Proceedings of the IEEE/CVF International Conference on Computer Vision},
  pages={4195--4205},
  year={2023}
}

@article{fm,
  title={Flow matching for generative modeling},
  author={Lipman, Yaron and Chen, Ricky TQ and Ben-Hamu, Heli and Nickel, Maximilian and Le, Matt},
  journal={arXiv preprint arXiv:2210.02747},
  year={2022}
}

@article{text1,
  title={Photorealistic text-to-image diffusion models with deep language understanding},
  author={Saharia, Chitwan and Chan, William and Saxena, Saurabh and Li, Lala and Whang, Jay and Denton, Emily L and Ghasemipour, Kamyar and Gontijo Lopes, Raphael and Karagol Ayan, Burcu and Salimans, Tim and others},
  journal={Advances in neural information processing systems},
  volume={35},
  pages={36479--36494},
  year={2022}
}

@article{text2,
  title={Sdxl: Improving latent diffusion models for high-resolution image synthesis},
  author={Podell, Dustin and English, Zion and Lacey, Kyle and Blattmann, Andreas and Dockhorn, Tim and M{\"u}ller, Jonas and Penna, Joe and Rombach, Robin},
  journal={arXiv preprint arXiv:2307.01952},
  year={2023}
}

@article{text4,
  title={Hierarchical text-conditional image generation with clip latents},
  author={Ramesh, Aditya and Dhariwal, Prafulla and Nichol, Alex and Chu, Casey and Chen, Mark},
  journal={arXiv preprint arXiv:2204.06125},
  volume={1},
  number={2},
  pages={3},
  year={2022}
}

@inproceedings{image1,
  title={Palette: Image-to-image diffusion models},
  author={Saharia, Chitwan and Chan, William and Chang, Huiwen and Lee, Chris and Ho, Jonathan and Salimans, Tim and Fleet, David and Norouzi, Mohammad},
  booktitle={ACM SIGGRAPH 2022 conference proceedings},
  pages={1--10},
  year={2022}
}

@article{image2,
  title={Diffusion Model-Based Image Editing: A Survey},
  author={Huang, Yi and Huang, Jiancheng and Liu, Yifan and Yan, Mingfu and Lv, Jiaxi and Liu, Jianzhuang and Xiong, Wei and Zhang, He and Cao, Liangliang and Chen, Shifeng},
  journal={IEEE Transactions on Pattern Analysis and Machine Intelligence},
  year={2025},
  publisher={IEEE}
}

@inproceedings{image3,
  title={Smartbrush: Text and shape guided object inpainting with diffusion model},
  author={Xie, Shaoan and Zhang, Zhifei and Lin, Zhe and Hinz, Tobias and Zhang, Kun},
  booktitle={Proceedings of the IEEE/CVF conference on computer vision and pattern recognition},
  pages={22428--22437},
  year={2023}
}

@inproceedings{con1,
  title={Adding conditional control to text-to-image diffusion models},
  author={Zhang, Lvmin and Rao, Anyi and Agrawala, Maneesh},
  booktitle={Proceedings of the IEEE/CVF international conference on computer vision},
  pages={3836--3847},
  year={2023}
}

@article{con3,
  title={Ip-adapter: Text compatible image prompt adapter for text-to-image diffusion models},
  author={Ye, Hu and Zhang, Jun and Liu, Sibo and Han, Xiao and Yang, Wei},
  journal={arXiv preprint arXiv:2308.06721},
  year={2023}
}

@article{con4,
  title={Unicontrol: A unified diffusion model for controllable visual generation in the wild},
  author={Qin, Can and Zhang, Shu and Yu, Ning and Feng, Yihao and Yang, Xinyi and Zhou, Yingbo and Wang, Huan and Niebles, Juan Carlos and Xiong, Caiming and Savarese, Silvio and others},
  journal={arXiv preprint arXiv:2305.11147},
  year={2023}
}

@article{lora,
  title={Lora: Low-rank adaptation of large language models.},
  author={Hu, Edward J and Shen, Yelong and Wallis, Phillip and Allen-Zhu, Zeyuan and Li, Yuanzhi and Wang, Shean and Wang, Lu and Chen, Weizhu and others},
  journal={ICLR},
  volume={1},
  number={2},
  pages={3},
  year={2022}
}

@inproceedings{adapter,
  title={Parameter-efficient transfer learning for NLP},
  author={Houlsby, Neil and Giurgiu, Andrei and Jastrzebski, Stanislaw and Morrone, Bruna and De Laroussilhe, Quentin and Gesmundo, Andrea and Attariyan, Mona and Gelly, Sylvain},
  booktitle={International conference on machine learning},
  pages={2790--2799},
  year={2019},
  organization={PMLR}
}

@article{fid,
  title={Gans trained by a two time-scale update rule converge to a local nash equilibrium},
  author={Heusel, Martin and Ramsauer, Hubert and Unterthiner, Thomas and Nessler, Bernhard and Hochreiter, Sepp},
  journal={Advances in neural information processing systems},
  volume={30},
  year={2017}
}

@article{adamW,
  title={Decoupled weight decay regularization},
  author={Loshchilov, Ilya and Hutter, Frank},
  journal={arXiv preprint arXiv:1711.05101},
  year={2017}
}

@inproceedings{cmpm,
  title={Deep cross-modal projection learning for image-text matching},
  author={Zhang, Ying and Lu, Huchuan},
  booktitle={Proceedings of the European conference on computer vision (ECCV)},
  pages={686--701},
  year={2018}
}

@misc{qwen3,
      title={Qwen3 Technical Report}, 
      author={An Yang and Anfeng Li and Baosong Yang and Beichen Zhang and Binyuan Hui and Bo Zheng and Bowen Yu and Chang Gao and Chengen Huang and Chenxu Lv and Chujie Zheng and Dayiheng Liu and Fan Zhou and Fei Huang and Feng Hu and Hao Ge and Haoran Wei and Huan Lin and Jialong Tang and Jian Yang and Jianhong Tu and Jianwei Zhang and Jianxin Yang and Jiaxi Yang and Jing Zhou and Jingren Zhou and Junyang Lin and Kai Dang and Keqin Bao and Kexin Yang and Le Yu and Lianghao Deng and Mei Li and Mingfeng Xue and Mingze Li and Pei Zhang and Peng Wang and Qin Zhu and Rui Men and Ruize Gao and Shixuan Liu and Shuang Luo and Tianhao Li and Tianyi Tang and Wenbiao Yin and Xingzhang Ren and Xinyu Wang and Xinyu Zhang and Xuancheng Ren and Yang Fan and Yang Su and Yichang Zhang and Yinger Zhang and Yu Wan and Yuqiong Liu and Zekun Wang and Zeyu Cui and Zhenru Zhang and Zhipeng Zhou and Zihan Qiu},
      year={2025},
      eprint={2505.09388},
      archivePrefix={arXiv},
      primaryClass={cs.CL},
      url={https://arxiv.org/abs/2505.09388}, 
}

@inproceedings{lup,
  title={Unsupervised pre-training for person re-identification},
  author={Fu, Dengpan and Chen, Dongdong and Bao, Jianmin and Yang, Hao and Yuan, Lu and Zhang, Lei and Li, Houqiang and Chen, Dong},
  booktitle={Proceedings of the IEEE/CVF conference on computer vision and pattern recognition},
  pages={14750--14759},
  year={2021}
}

@article{qwenvl,
  title={Qwen2.5-vl technical report},
  author={Bai, Shuai and Chen, Keqin and Liu, Xuejing and Wang, Jialin and Ge, Wenbin and Song, Sibo and Dang, Kai and Wang, Peng and Wang, Shijie and Tang, Jun and others},
  journal={arXiv preprint arXiv:2502.13923},
  year={2025}
}

@article{omini,
  title={OminiControl: Minimal and Universal Control for Diffusion Transformer},
  author={Tan, Zhenxiong and Liu, Songhua and Yang, Xingyi and Xue, Qiaochu and Wang, Xinchao},
  booktitle={Proceedings of the IEEE/CVF International Conference on Computer Vision},
  year={2025}
}

@inproceedings{hqedit,
  title={Hq-edit: A high-quality dataset for instruction-based image editing},
  author={Hui, Mude and Yang, Siwei and Zhao, Bingchen and Shi, Yichun and Wang, Heng and Wang, Peng and Xie, Cihang and Zhou, Yuyin},
  booktitle={ICLR},
  year={2025}
}

@inproceedings{market,
  title={Scalable person re-identification: A benchmark},
  author={Zheng, Liang and Shen, Liyue and Tian, Lu and Wang, Shengjin and Wang, Jingdong and Tian, Qi},
  booktitle={Proceedings of the IEEE international conference on computer vision},
  pages={1116--1124},
  year={2015}
}

@inproceedings{msmt,
  title={Person transfer gan to bridge domain gap for person re-identification},
  author={Wei, Longhui and Zhang, Shiliang and Gao, Wen and Tian, Qi},
  booktitle={Proceedings of the IEEE conference on computer vision and pattern recognition},
  pages={79--88},
  year={2018}
}

@inproceedings{cuhk02,
  title={Locally aligned feature transforms across views},
  author={Li, Wei and Wang, Xiaogang},
  booktitle={Proceedings of the IEEE conference on computer vision and pattern recognition},
  pages={3594--3601},
  year={2013}
}

@inproceedings{cuhk03,
  title={Deepreid: Deep filter pairing neural network for person re-identification},
  author={Li, Wei and Zhao, Rui and Xiao, Tong and Wang, Xiaogang},
  booktitle={Proceedings of the IEEE conference on computer vision and pattern recognition},
  pages={152--159},
  year={2014}
}

@inproceedings{viper,
  title={Viewpoint invariant pedestrian recognition with an ensemble of localized features},
  author={Gray, Douglas and Tao, Hai},
  booktitle={Computer Vision--ECCV 2008: 10th European Conference on Computer Vision, Marseille, France, October 12-18, 2008, Proceedings, Part I 10},
  pages={262--275},
  year={2008},
  organization={Springer}
}

@inproceedings{alpha,
  title={Alpha-clip: A clip model focusing on wherever you want},
  author={Sun, Zeyi and Fang, Ye and Wu, Tong and Zhang, Pan and Zang, Yuhang and Kong, Shu and Xiong, Yuanjun and Lin, Dahua and Wang, Jiaqi},
  booktitle={Proceedings of the IEEE/CVF conference on computer vision and pattern recognition},
  pages={13019--13029},
  year={2024}
}

@article{media,
  title={Mediapipe: A framework for building perception pipelines},
  author={Lugaresi, Camillo and Tang, Jiuqiang and Nash, Hadon and McClanahan, Chris and Uboweja, Esha and Hays, Michael and Zhang, Fan and Chang, Chuo-Ling and Yong, Ming Guang and Lee, Juhyun and others},
  journal={arXiv preprint arXiv:1906.08172},
  year={2019}
}

@inproceedings{solider,
  title={Beyond appearance: a semantic controllable self-supervised learning framework for human-centric visual tasks},
  author={Chen, Weihua and Xu, Xianzhe and Jia, Jian and Luo, Hao and Wang, Yaohua and Wang, Fan and Jin, Rong and Sun, Xiuyu},
  booktitle={Proceedings of the IEEE/CVF conference on computer vision and pattern recognition},
  pages={15050--15061},
  year={2023}
}

@inproceedings{swin,
  title={Swin transformer: Hierarchical vision transformer using shifted windows},
  author={Liu, Ze and Lin, Yutong and Cao, Yue and Hu, Han and Wei, Yixuan and Zhang, Zheng and Lin, Stephen and Guo, Baining},
  booktitle={Proceedings of the IEEE/CVF international conference on computer vision},
  pages={10012--10022},
  year={2021}
}

@inproceedings{FAFA,
  author    = {Liu, Delong and Li, Haiwen and Hou, Zhaohui and
               Zhao, Zhicheng and Su, Fei and Dong, Yuan},
  title     = {Automatic Synthetic Data and Fine-grained Adaptive Feature
               Alignment for Composed Person Retrieval},
  booktitle = {Advances in Neural Information Processing Systems},
  year      = {2025},
  volume    = {38},
  pages     = {129448--129479},
  doi       = {10.52202/085713-3894}
}

\ifarxivappendix
\clearpage
\appendix
\renewcommand{\thefigure}{A\arabic{figure}}
\renewcommand{\thetable}{A\arabic{table}}
\renewcommand{\theequation}{A\arabic{equation}}
\setcounter{figure}{0}
\setcounter{table}{0}
\setcounter{equation}{0}

\section{Additional Details of Data Synthesis}
\label{A}
\subsection{Details of Data Preparation}

To generate person images that are both realistic and aligned with expectations, we train the Seed Person Image Generator (SPG) and the Identity Preservation Generator (IDPG). Essential data preparation precedes this training.  

For zero-shot generator training, we map CUHK-PEDES, ICFG-PEDES, and RSTPReid training and test images to source ReID identities using the dataset name and filename. We exclude all matched source identities before sampling. We then sample 100 identities in total from CUHK03~\cite{cuhk03}, CUHK02~\cite{cuhk02}, Market-1501~\cite{market}, MSMT17~\cite{msmt}, and VIPeR~\cite{viper}, taking three images per identity. A multimodal language model~\cite{qwenvl} generates two captions for each of these 300 images using the instructions in Figure~\ref{figa1}. In few-shot adaptation, SPG uses available image--text pairs from the sampled target training identities. In cross-domain experiments, the labeled pairs come from the source domain.

For retrieval pre-training, all image--text datasets use supervised image--text alignment. When a comparison dataset lacks identity labels, each image--text pair is assigned a distinct pseudo-identity. In TIPS, retained views of the same seed share an identity label. The SPG-only condition in Table~\ref{tab5} omits identity-preserving expansion.

For IDPG, identical training data are used across all settings, and each sample comprises a reference image, a relative description, and a target image. The image source remains the same 300 images collected from the five datasets. As each identity has three images, any two images of the same identity form three distinct unordered pairs. Each pair is passed to the MLLM, which follows the instruction below to generate the relative description.  

\begin{quote}
You will be provided with two images of the same person. Your task is to generate two \textbf{relative descriptions} that focus only on the differences in lighting, viewpoint, background scene, human status (pose, expression, etc.), and carried items. Do not describe any similarities and do not include explanations, reasoning, or preambles such as ``Compared to the other image.'' Just output the differences. Use the following strict format:  

\textit{[1] (Differences observed when using Image1 as reference to describe Image2.)}

\textit{[2] (Differences observed when using Image2 as reference to describe Image1.)}

Output only the two lines above and nothing else.
\end{quote}

Consequently, each image pair yields two triplet annotations, resulting in 600 triplets that are used to train IDPG.

\begin{figure*}

\centering
\small
  \includegraphics[width=1\textwidth]{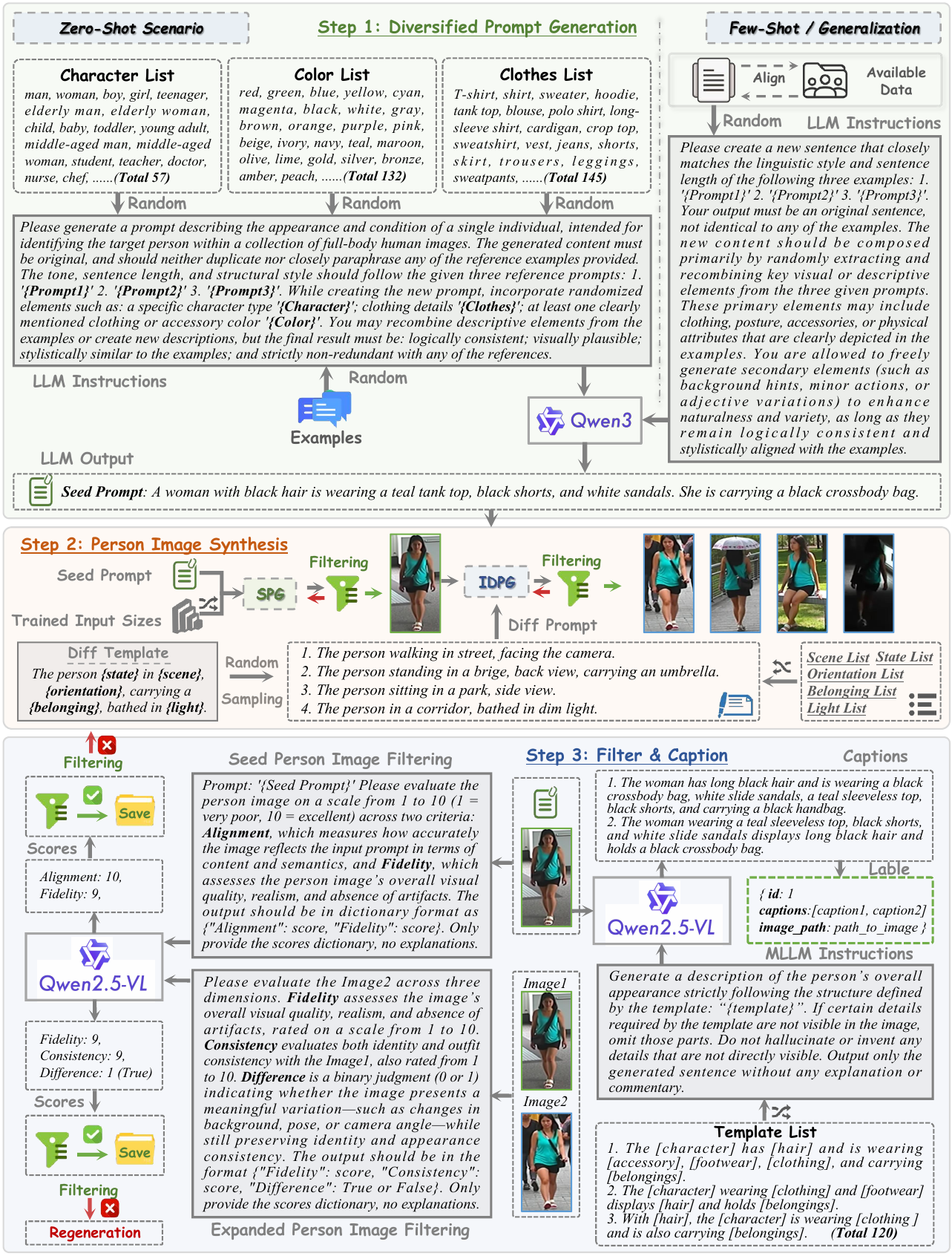}
  \caption{Pipeline of TIPS framework with detailed instruction design.}
  \label{figa1}
\end{figure*}

\subsection{Details of the TIPS Framework}
The complete workflow and detailed instructions of our automated Text-Image Pairs Synthesis (TIPS) framework are illustrated in Figure~\ref{figa1}, consisting of three stages: diversified prompt generation driven by Large Language Model (LLM) \cite{qwen3}, identity-preserving person image generation, and image quality filtering with caption generation. Each component is described in detail in the following subsections.

\subsubsection{Diversified Prompt Generation}
In zero-shot scenarios, we strive to generate person prompts with sufficient diversity and minimal repetition. Therefore, we design the instructions as depicted in Figure~\ref{figa1}, containing three critical random elements: the suggested character, color, and clothing. These elements are randomly selected from pre-defined lists, and the resulting sentences are explicitly required to include the recommended descriptive elements to enhance the coverage and diversity of the generated prompts. However, extensive generation inevitably leads to identical combinations, causing similar prompt outputs. To mitigate this, the instructions also incorporate three randomly selected examples from SPG's training data, ensuring output stability and maximizing textual diversity simultaneously.  

In few-shot and generalization scenarios, to better approximate the style of manual annotations, we redesign the prompt generation instructions. Three reference sentences are randomly selected from existing texts to guide sentence length and style. The LLM is then tasked to form new sentences using elements appearing in these three reference sentences. This design not only helps the language style approximate manual annotations but also stabilizes SPG's generation and aligns the outputs closely with the training domain distribution since all elements provided to the LLM have previously appeared during SPG training. With the above strategies, we can automatically generate a large quantity of qualified textual prompts suitable for various scenarios.

\begin{figure*}

\centering
\small
  \includegraphics[width=1\textwidth]{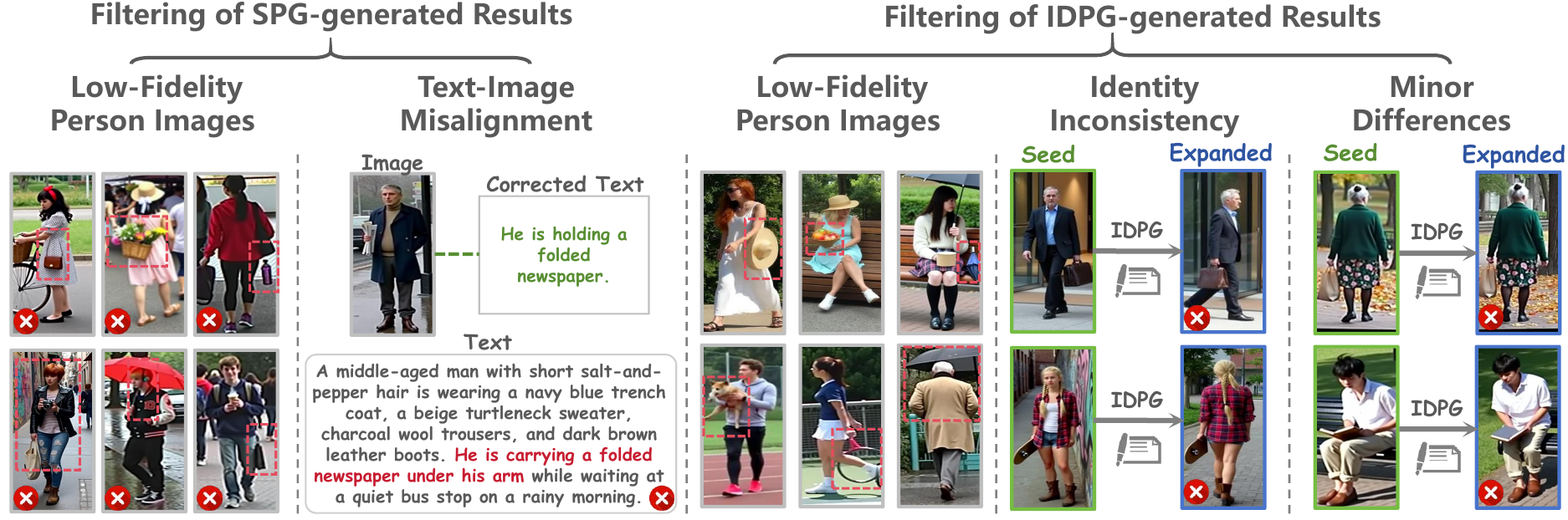}
  \caption{Representative examples of samples filtered out during the data selection process. From left to right, each panel corresponds respectively to two evaluation dimensions for SPG and three for IDPG. Samples shown here are excluded due to low scores in their corresponding evaluation dimensions. Red boxes highlight issues related to image naturalness and fidelity.}
  \label{figa7}
\end{figure*}

\subsubsection{Identity-Preserving Person Image Synthesis}
After generating prompts, the corresponding SPG and IDPG trained for each scenario are used to synthesize person images. Initially, SPG generates a seed person image for each prompt. Although the physical resolution of generated images is fixed at $192 \times 384$, we simulate real-world multi-resolution scenarios by adjusting the image size conditions, thereby achieving ``multi-resolution" seed person image generation with varying clarity levels. The resolution conditions used for image generation are randomly selected from a pre-defined size list employed during SPG training, ensuring stable and consistent image quality. All seed images undergo MLLM filtering after generation, and any images failing the filtering criteria are regenerated.

After seed image generation, a single image corresponding to a new identity is obtained. The responsibility of IDPG is to expand this single image into an image set of the same identity. Through training, IDPG acquires the ability to generate identity-preserving target images, where a reference image and relative textual differences serve as inputs, and the generated outputs match both the identity of the reference image and the provided textual differences. Therefore, the seed person image serves as the reference image, and four relative textual differences are randomly generated for each seed image from multiple pre-defined lists, using the difference-text template illustrated in Figure~\ref{figa1}. These relative texts and the reference seed image are then fed into IDPG to produce four expanded images. These images must also pass MLLM filtering criteria, and any images failing to meet these conditions are regenerated. Thus, we ultimately obtain five person images sharing the same identity.

\subsubsection{Filter and Caption}

After obtaining five images of the same identity, corresponding textual annotations are generated to form image-text pairs suitable for training Text-based Person Retrieval (TPR) models. We next detail the MLLM-based filtering criteria. The filtering of seed person images generated by SPG relies on two dimensions, as illustrated in Fig.~\ref{figa1}. The first criterion evaluates the alignment between the generated seed images and their textual prompts; higher alignment scores indicate that the generated content faithfully reflects the intended description. The second criterion assesses intrinsic image quality, ensuring that the generated person images exhibit high fidelity, natural realism, and minimal artifacts. Both dimensions are scored on a 1--10 scale, and only images achieving scores of 9 or above in both criteria pass the filtering step, thereby guaranteeing high-quality seed images. Under the zero-shot setting, the overall rejection rate based on these criteria is 19.6\% (15.5\% low-fidelity images, 4.6\% text-image misalignment, and 0.5\% failing both), compared with 17.5\% under the few-shot setting (14.3\% low-fidelity, 3.6\% misalignment, 0.4\% both) and 14.6\% under the generalization setting (11.9\% low-fidelity, 3.1\% misalignment, 0.4\% both).

For expanded images generated by IDPG, three filtering criteria are applied individually to each image. The inputs to this filtering step include the seed image and its corresponding expanded version. The first criterion again evaluates image quality, consistent with the SPG filtering step described above. The second checks identity consistency between the expanded and reference images, ensuring that crucial identity information remains intact. The third criterion assesses variability, requiring the expanded image to exhibit noticeable differences from the seed reference image. The first two dimensions adopt the same 1--10 scoring scale, with scores required to reach at least 9. The third employs binary classification, where the MLLM determines whether the expanded image displays sufficient distinction; images failing this requirement are discarded. The rejection rate for expanded images remains relatively stable across scenarios, averaging 36.2\%, with 23.0\% attributed to low-fidelity images, 10.5\% to identity inconsistency, and 3.9\% to insufficient variation. This strict multi-dimensional filtering significantly suppresses identity drift in the final dataset. Fig.~\ref{figa7} provides an intuitive illustration of the person images generated by SPG and IDPG that were filtered out across various dimensions, clearly demonstrating the effectiveness of our stringent filtering criteria. Furthermore, Fig.~\ref{figa8} shows additional IDPG-generated images that were rejected despite closely approaching the identity-consistency threshold (scoring an 8), further highlighting the strictness of the filtering process.

\begin{figure*}[!t]
\centering
\includegraphics[width=0.8\linewidth]{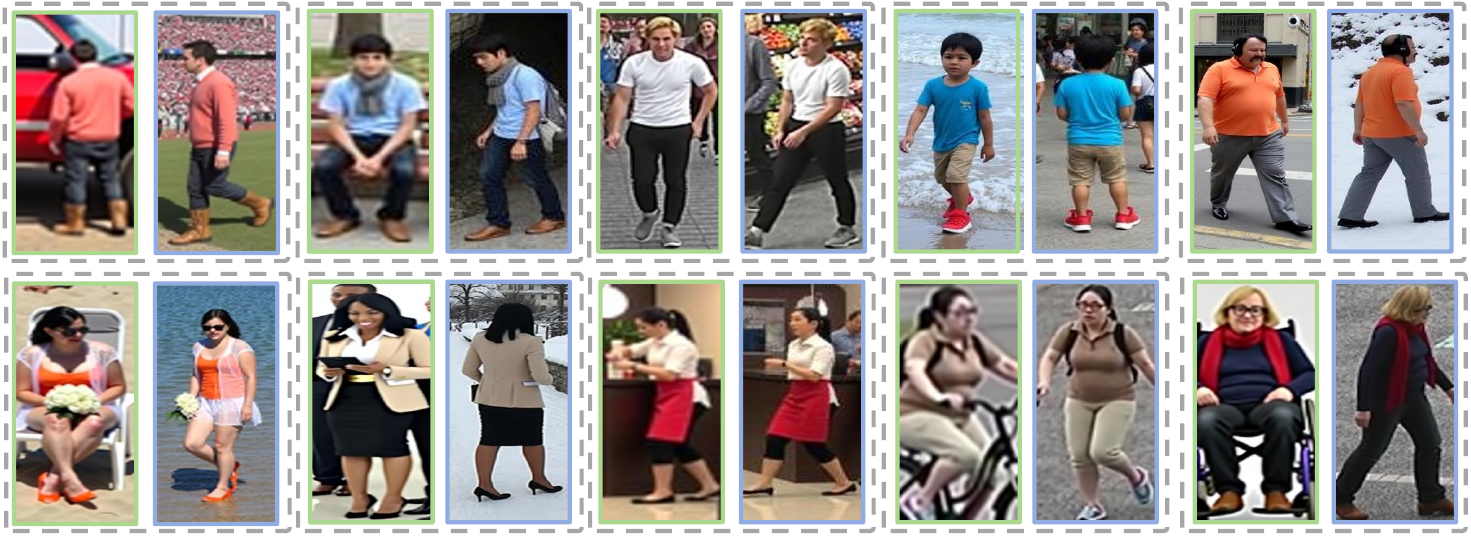}
\caption{Ten data groups with an MLLM identity-consistency score of 8. For each group, the left image shows the seed character generated by SPG, and the right image shows the extended character generated by IDPG.}
\label{figa8}
\end{figure*}

Subsequently, after filtering, two distinct captions are generated for each of the five retained images belonging to the same identity. As illustrated in Fig.~\ref{figa1}, this process involves randomly selecting two different templates from a predefined set of 120 templates. Each template is independently inserted into an instruction and provided to the MLLM, resulting in two distinct captions for each image. The template set ensures structural diversity in the final captions of the dataset, consequently improving the robustness of retrieval models trained on the textual modality.

\section{Generator Conditioning and Joint Attention}
\label{B}
\textbf{Seed clarity.} Low-resolution data is prevalent in TPR, yet traditional fine-tuning methods struggle to generate domain-adaptive person images. Standard bucket-based training \cite{sdxl, flux} faces two limitations: first, it requires numerous samples for each resolution bucket (impractical for few-shot TPR); second, it is constrained by the 32-pixel grid alignment in mainstream DiT-based models \cite{dit} like Flux. To overcome these issues, our proposed SPG employs a parametric resolution control strategy. It is trained at a fixed physical resolution and conditioned on resolution parameters $(w_r, h_r)$ via the text encoder, allowing image clarity to vary at inference while the output grid remains fixed.

\textbf{Reference identity.} Although SPG can generate person images consistent with the target-domain distribution, diffusion models' stochastic nature may produce images with differing identities, even when identical prompts are used. To achieve identity-preserving generation, inspired by dual-image generative models \cite{hqedit,omini}, we design the IDPG. This generator concatenates reference person image features with noisy target person images at the latent level, effectively introducing image conditions without modifying the model structure. Guided by difference prompts, the model predicts the target person images, achieving text-based expansion of identity-consistent images given a reference image. IDPG trains on real same-identity pairs, using a difference instruction in place of the full target caption. The two generators have separate LoRA parameters. Within IDPG, the same LoRA weights act on both reference and target image tokens, adapting both the representation of the reference and the way the target uses it.

\textbf{Preliminaries.} Both SPG and IDPG are built upon the Flux architecture, a Diffusion Transformer (DiT) model. The model takes a noisy target latent $Z_{\text{tgt}}$ (derived via VAE) and a condition embedding as inputs. The backbone uses joint attention over text and image tokens. The image-query projection and the text contributions to the keys and values are given by

\begin{equation}
\label{eq:base_attn}
\begin{aligned}
Q_{\mathrm{img}} &= \mathbf{W}_Q\phi(Z), & K_{\mathrm{txt}} &= \mathbf{W}_K C,\\
V_{\mathrm{txt}} &= \mathbf{W}_V C, & C &= \tau(P).
\end{aligned}
\end{equation}
\noindent where $\mathbf{W}_{\{Q,K,V\}}$ are learnable projection matrices, $\phi(\cdot)$ denotes the patchification of image latents, $\tau(\cdot)$ represents the pre-trained text encoder, and $P$ denotes the input prompt tokens. Image tokens also supply keys and values in joint attention. For IDPG, these include the reference tokens alongside the noisy target tokens.

Let $c,t,r$ index the text, noisy target, and reference tokens. For one attention head of dimension $d$, the output for target queries in IDPG is
\begin{equation}
\begin{aligned}
O_t &= \operatorname{softmax}\!\left(\widetilde Q_t\widetilde K^{\top}/\sqrt d\right)V,\\
K &= [K_c;K_t;K_r],\quad V=[V_c;V_t;V_r].
\end{aligned}
\label{eq:app-joint}
\end{equation}
Tildes indicate rotary positional encoding of queries and keys. The two image grids retain their row and column coordinates, and the reference grid receives a horizontal offset: $p_r(i,j)=p_t(i,j)+(0,0,\Delta_w)$. Target queries thus match reference keys and aggregate reference values while denoising the target. The reference stays clean, and the flow-matching loss is evaluated on the target only.

Matching the clarity of generated images to the gallery is a design motivation. FID measures an image-distribution discrepancy, while retrieval also depends on the alignment of captions and the consistency of identity labels. Table~\ref{tab5} illustrates why FID alone cannot predict retrieval accuracy.

\begin{figure*}[!t]
    \centering
    \includegraphics[width=1\linewidth]{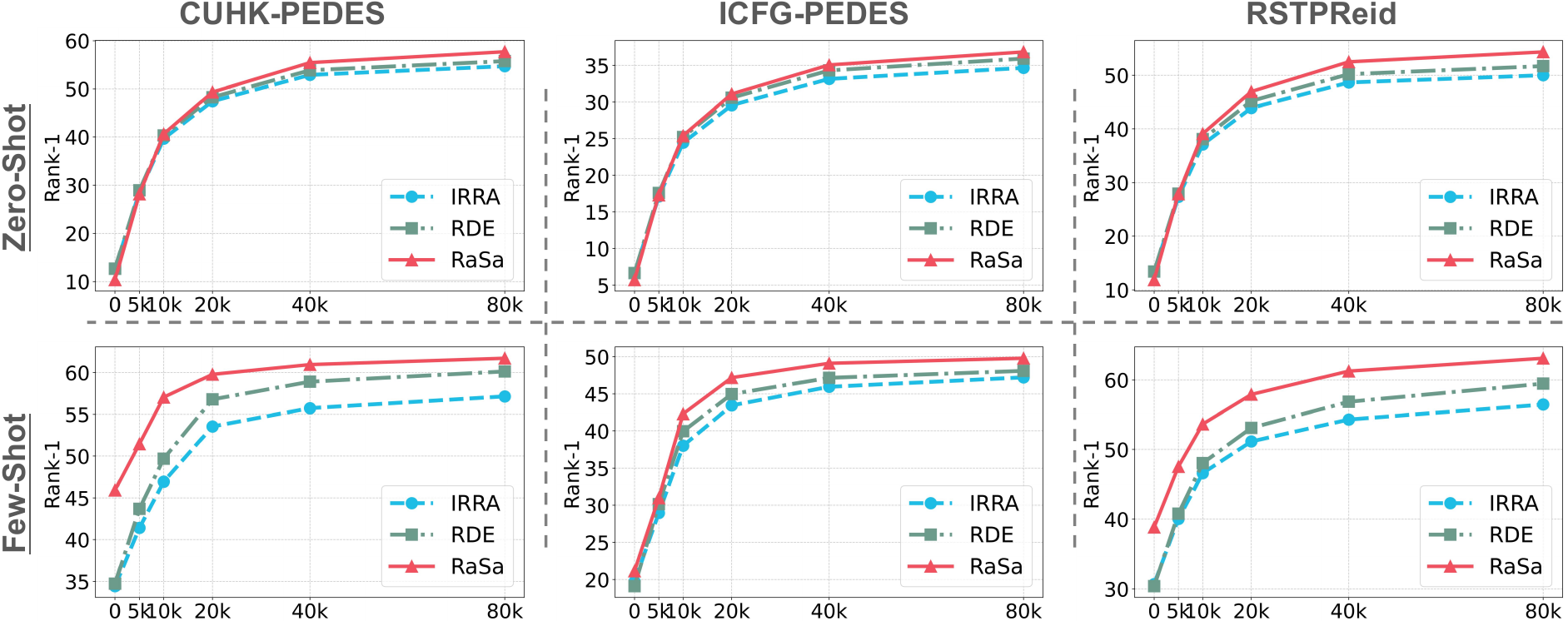}
    
    \caption{Impact of the Amount of Data Expansion via the TIPS Framework on Zero-shot and Few-shot TPR Performance. The top three plots correspond to the zero-shot setting, while the bottom three correspond to the few-shot setting. From left to right, the three columns show performance variation curves on the CUHK-PEDES, ICFG-PEDES, and RSTPReid datasets, respectively. In each subplot, the X-axis indicates the number of text prompts generated by the TIPS framework, with the corresponding number of image-text pairs being ten times that value.}
    \label{figa4}
\end{figure*}

\section{Additional Details}
\subsection{Datasets Details} 
\textbf{CUHK-PEDES} \cite{cuhk} (CUHK) serves as a foundational benchmark for text-to-person retrieval, containing 40,206 images and 80,412 manually annotated textual descriptions across 13,003 unique identities. The dataset is formally partitioned into three subsets: a training set with 11,003 identities, a validation set comprising 3,078 images and 6,158 descriptions for 1,000 identities, and a test set of 3,074 images paired with 6,156 descriptions representing another 1,000 identities. Each image is associated with two independent textual annotations, with an average description length exceeding 23 words to ensure comprehensive semantic coverage.

\textbf{ICFG-PEDES} \cite{icfg} (ICFG) offers 54,522 precisely aligned image-text pairs spanning 4,102 identities, distinguished by its single-description-per-image annotation strategy. The textual component demonstrates lexical richness through 5,554 unique vocabulary terms, with descriptions averaging 37 words for detailed attribute specification. Dataset division yields 34,674 training pairs across 3,102 identities and 19,848 test pairs for the remaining 1,000 identities, emphasizing granular identity representation through text-visual correspondence.

\textbf{RSTPReid} \cite{rstp} (RSTP) addresses practical surveillance challenges through multi-camera acquisition, containing 20,505 images and 41,010 textual descriptions for 4,101 identities captured across 15 viewpoints. Each identity features five cross-view images accompanied by dual descriptions, all maintaining a minimum length of 23 words. The dataset follows a structured partitioning scheme with 3,701 identities for training, while both validation and test sets contain 200 identities each, facilitating rigorous evaluation under real-world deployment conditions.

\subsection{Generator Training Settings}
Models are optimized via AdamW \cite{adamW} (learning rate $1 \times 10^{-5}$, 10-step warmup, weight decay 0.01) for 20{,}000 steps, with batch size 1 per GPU and 2-step gradient accumulation. Inputs are resized to $192 \times 384$. To enhance robustness, resolution conditions (SPG) and differential captions (IDPG) are randomly dropped at 20\% and 10\% probabilities, respectively.

\subsection{Method Efficiency}
On two 80\,GB H800 GPUs, training SPG and IDPG takes 4\,h 19\,min and 6\,h 43\,min per scenario, respectively. Generating 400{,}000 image--text pairs takes 134\,h 58\,min. The resulting dataset can be reused for multiple retrieval models.

We measured retrieval on a single GPU with 6{,}156 CUHK text queries and 3{,}074 gallery images. Retrieval time for all queries without TTA and with cached previews was 5.34/11.18\,s for IRRA, 11.22/21.45\,s for RDE, and 510.37/516.61\,s for RaSa. Cached-preview times include encoding and fusion. Generating a new preview takes a further 2.75\,s per query. Adding that time to the cached retrieval time divided by 6{,}156 gives uncached estimates of 2.752, 2.753, and 2.834\,s per query, respectively. These estimates use amortized benchmark times. We did not measure single-request end-to-end latency separately.

\section{Additional Results}
\label{D}
\subsection{Additional Ablation Studies}
\label{D1}
\subsubsection{Impact of Expanded Data Quantity in TIPS}

\begin{figure}[!t]
  \centering
  \includegraphics[width=1\linewidth]{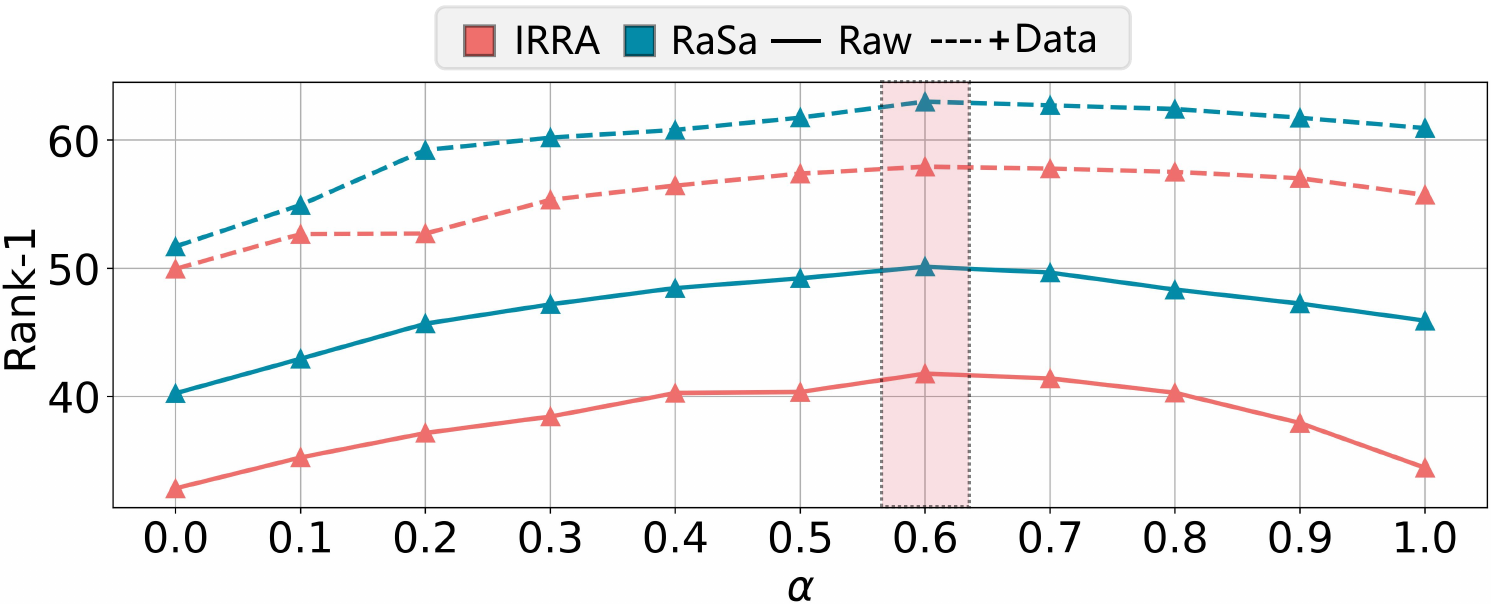} 
  \caption{Retrieval performance of different methods with TTA using varying $\alpha$ values under the few-shot scenario on the CUHKdataset. Optimal $\alpha$ values are highlighted in red boxes.}
  \label{figa5}
\end{figure}

Fig. \ref{figa4} illustrates how varying the quantity of expanded data influences retrieval performance under both zero-shot and few-shot settings. Under both scenarios and across each dataset, a consistent trend is observed: as the number of text prompts expanded by TIPS increases, the retrieval performance improves gradually, with the rate of improvement diminishing as the quantity continues to increase. Specifically, retrieval performance rises rapidly until the number of expanded prompts reaches approximately 20,000. Beyond this threshold, the performance continues to improve, albeit at a significantly reduced pace. Ultimately, to balance performance and efficiency, we choose to expand 40,000 prompts for each scenario using the TIPS framework, resulting in a total of 400,000 trainable image-text pair samples.

\subsubsection{TTA Hyperparameter $\alpha$}

Fig. \ref{figa5} analyzes the impact of the TTA hyperparameter $\alpha$ on retrieval performance under the few-shot setting using the CUHK-PEDES dataset. When $\alpha=0$, retrieval is conducted solely based on preview images generated from the textual queries in the test set. It is evident that even in this scenario, the model achieves reasonable performance without specific optimization, establishing a prerequisite condition for the effectiveness of TTA. To fully leverage the capability of TTA, it is necessary to identify the optimal balance between textual retrieval and preview-image-based retrieval. As demonstrated in the figure, the optimal hyperparameter under the current experimental setup is found to be $\alpha = 0.6$, which is consequently adopted as a general parameter setting in the few-shot scenario. In practical applications, regardless of the specific scenario, since TTA does not require any modification to the training procedure, the optimal value of $\alpha$ can be rapidly determined through a grid search on a validation set. Thus, TTA can be effectively activated to achieve stable performance improvements when ultimate retrieval performance is desired.

\subsubsection{Impact of LoRA Rank Configurations}
\begin{figure}[t]
  \centering
  \includegraphics[width=1\linewidth]{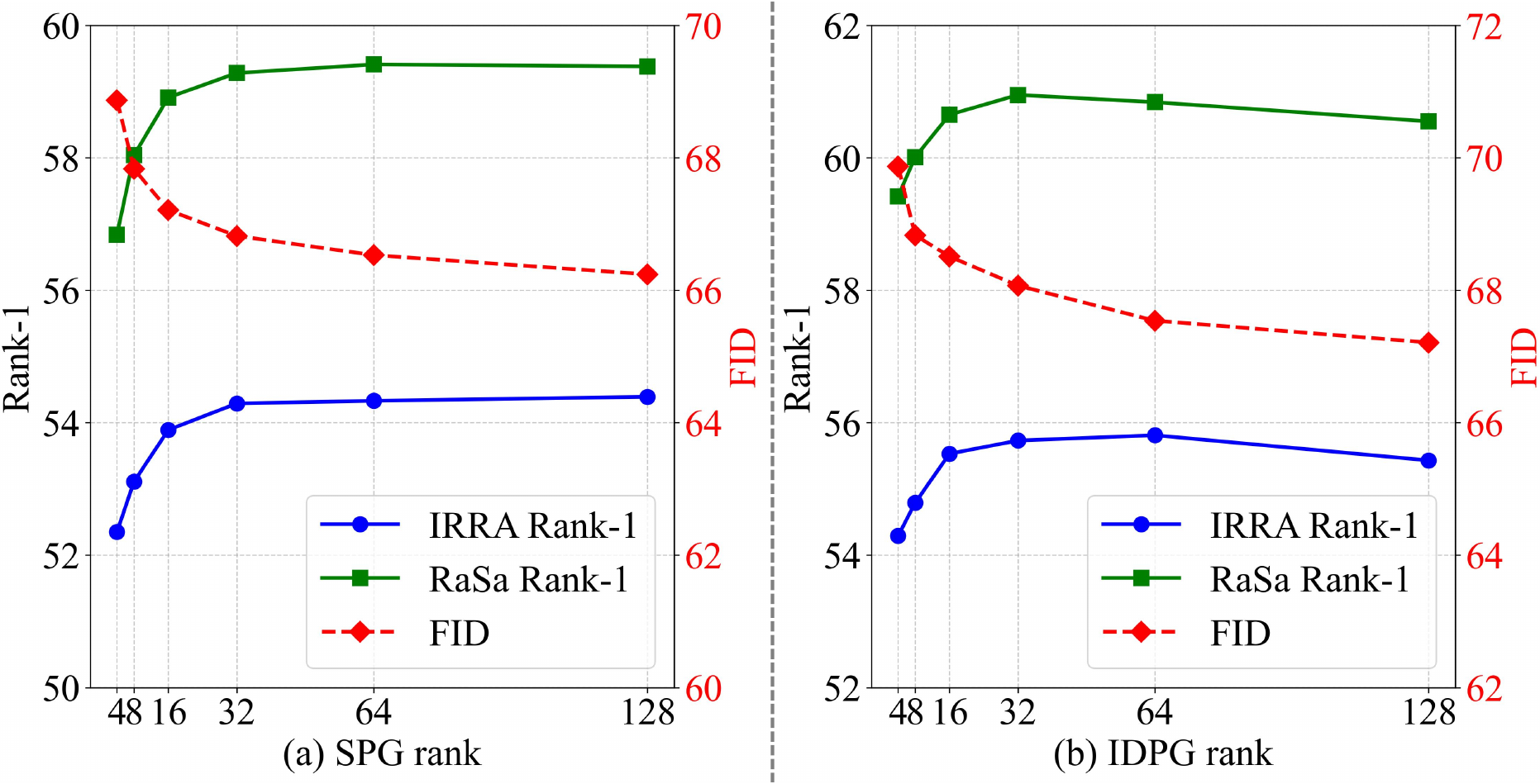}
  \caption{SPG and IDPG LoRA rank impact on retrieval performance and expanded data distribution. (a) effect of SPG rank settings on performance; (b) effect of IDPG rank settings on performance with SPG rank fixed at 32.}
  \label{figa6}
\end{figure}

We selected LoRA rank 32 on the CUHK-PEDES validation split to balance retrieval accuracy and adaptation cost. Figure~\ref{figa6} reports evaluation on the test split after this choice. Panel (a) varies SPG rank. Panel (b) holds SPG rank at 32 and varies IDPG rank. Rank 64 performs better on some metrics, so rank 32 should be interpreted as the validation-selected operating point.

\subsubsection{Resolution Control and Image Quality}
\label{sec:ablation_resolution}

To provide a comprehensive assessment of how pixel-level resolution control influences retrieval performance, we conduct systematic experiments evaluating several resolution conditioning strategies within our TIPS framework. Using IRRA as the baseline model on the CUHK dataset under both zero-shot and few-shot settings, we compare four distinct resolution control variants to validate the effectiveness of our design.

\begin{table}[!t]
\small
\centering
\begin{tabular}{c|cc|cc}
\toprule
\textbf{Method} & \multicolumn{2}{c|}{\textbf{Zero-Shot}} & \multicolumn{2}{c}{\textbf{Few-Shot}} \\
\cmidrule{2-5}
 & Rank-1 & mAP & Rank-1 & mAP \\
\midrule
Baseline & -- & -- & 34.44 & 32.57 \\
w/o size & 51.23 & 46.85 & 54.04 & 48.79 \\
Low & 51.93 & 47.22 & 54.90 & 49.36 \\
High & 50.18 & 45.92 & 53.15 & 47.64 \\
\textbf{Ours} & \textbf{52.89} & \textbf{47.81} & \textbf{55.73} & \textbf{49.72} \\
\bottomrule
\end{tabular}
\caption{Performance comparison of different resolution control strategies in SPG.}
\label{taba4}
\end{table}

The experimental settings are defined as follows: \textbf{w/o size} removes all resolution conditioning during SPG inference, yielding images without explicit size guidance; \textbf{Low} uniformly applies the lowest resolution used during training; \textbf{High} enforces the highest training-time resolution; and \textbf{Ours} adopts our strategy of sampling resolution conditions randomly from the empirical training distribution during inference.

In Table~\ref{taba4}, random size conditions yield the highest R@1 in each setting. Disabling the size input at inference for the already trained SPG reduces zero-/few-shot R@1 by 1.66/1.69 percentage points. This intervention measures reliance on the input at inference. The separate standard-LoRA comparison in Table~\ref{tab:app-lora} evaluates models trained under matched conditions.

\subsubsection{Computational Efficiency and Data Reusability}

\begin{table*}[!t]
\small
\centering
\begin{tabular}{c|cc|cc|cc}
\toprule
\multirow{2}{*}{\textbf{Pre-training Data}}
& \multicolumn{2}{c|}{\textbf{CUHK}}
& \multicolumn{2}{c|}{\textbf{ICFG}}
& \multicolumn{2}{c}{\textbf{RSTP}} \\
\cmidrule{2-7}
& Rank-1 & mAP
& Rank-1 & mAP
& Rank-1 & mAP \\
\midrule
No Pre-training
& 34.44 & 32.57
& 19.73 & 10.20
& 30.70 & 24.65 \\
Ours (Reuse)
& 53.28 & 46.98
& 40.59 & 21.73
& 51.15 & 40.03 \\
Ours (Regeneration)
& \textbf{55.73} & \textbf{49.72}
& \textbf{45.94} & \textbf{24.75}
& \textbf{54.30} & \textbf{42.00} \\
\bottomrule
\end{tabular}
\caption{Performance comparison between data reuse and regeneration strategies in few-shot scenarios.}
\label{taba2}
\end{table*}

Data reusability offers a practical pathway toward improved computational efficiency. As shown in Table~\ref{taba2}, directly reusing the zero-shot expanded dataset without regeneration (\textbf{Ours (Reuse)}) already provides substantial performance gains across all few-shot benchmarks, achieving 53.28\% Rank-1 on CUHK, 40.59\% on ICFG, and 51.15\% on RSTP. This corresponds to an average improvement of 18.84\% Rank-1 over the no pre-training baseline, while entirely avoiding the computational overhead associated with data regeneration.

For applications requiring peak performance, regeneration (\textbf{Ours (Regeneration)}) leads to additional improvements of 2.45\% on CUHK, 5.35\% on ICFG, and 3.15\% on RSTP. These gains arise because retraining the generators allows the synthetic data distribution to better align with the target domain.

These findings indicate that although the initial data synthesis stage requires computational investment, the resulting synthetic datasets possess long-term reusability and scalability.

\subsubsection{LLM Scale and Robustness Analysis}
\label{sec:ablation_llm_scale}

To further investigate the influence of language model capacity on our TIPS framework, we conduct systematic experiments examining how different LLM scales affect downstream retrieval performance when generating textual prompts. Using IRRA as the baseline model on the CUHK dataset under both zero-shot and few-shot settings, we compare three variants of the Qwen3 \cite{qwen3} model family with varying parameter counts.

\begin{table}[!t]
\small
\centering

\begin{tabular}{c|cc|cc}
\toprule
\multirow{2}{*}{\textbf{LLM}}
& \multicolumn{2}{c|}{\textbf{Zero-Shot}}
& \multicolumn{2}{c}{\textbf{Few-Shot}} \\
\cmidrule{2-5}
& Rank-1 & mAP & Rank-1 & mAP \\
\midrule
Baseline & -- & -- & 34.44 & 32.57 \\
Qwen3-8B & 51.95 & 47.29 & 54.99 & 48.32 \\
Qwen3-14B & 52.53 & 47.76 & 55.60 & 49.18 \\
\textbf{Ours (Qwen3-32B)}
& \textbf{52.89} & \textbf{47.81}
& \textbf{55.73} & \textbf{49.72} \\
\bottomrule
\end{tabular}
\caption{Performance comparison across different LLM scales for prompt generation.}
\label{taba3}
\end{table}

As shown in Table~\ref{taba3}, replacing our default LLM with smaller variants leads to only marginal reductions in retrieval performance. The Qwen3-8B model achieves 51.95\% zero-shot Rank-1 compared with 52.89\% obtained using Qwen3-32B, representing a negligible decrease of 0.94\%. A similar trend is observed in few-shot settings, where Qwen3-8B yields 54.99\% Rank-1 versus 55.73\% with the full-scale model. These results indicate that the LLM's primary role within our framework is to produce semantically coherent and stylistically diverse prompts---a task that smaller models can accomplish effectively.

The observed robustness arises from two key design aspects. First, the diversity in prompt generation is primarily driven by our template-based and randomized instruction design rather than by the inherent generative capacity of the LLM. The incorporation of high-quality exemplars in the instruction prompts ensures that even smaller LLMs produce well-formed and structurally sound outputs suitable for image generation. Second, the subsequent MLLM-based filtering stage effectively mitigates limitations of weaker LLMs by removing low-quality or misaligned prompts, preventing errors from propagating to later stages of the pipeline.

These experiments collectively demonstrate that our framework exhibits strong robustness to variations in LLM scale, with differences across model sizes generally remaining within 1\%. The method does not rely heavily on large-scale language models or their raw generative capabilities, as stylistic variation at the prompt level is reliably regulated by template-based diversification and downstream quality control. This property has practical implications for resource-constrained deployments, in which smaller LLMs can be adopted without incurring meaningful performance degradation, thereby substantially reducing computational costs.

\subsubsection{MLLM Filtering and Captioning Strategies}
\label{sec:ablation_mllm}

To comprehensively evaluate the impact of MLLM-based filtering and captioning strategies on downstream TPR performance, we conduct extensive ablation studies using IRRA as the baseline model on the CUHK dataset under both zero-shot and few-shot settings. The experimental results, presented in Table~\ref{taba1}, systematically analyze the effects of different filtering strictness levels and the influence of template diversity in caption generation.

\begin{table*}[!t]
\small
\centering
\begin{tabular}{c|l|ccc|ccc}
\toprule
\multirow{2}{*}{\textbf{No.}}
& \multirow{2}{*}{\textbf{Method}}
& \multicolumn{3}{c|}{\textbf{Zero-Shot}}
& \multicolumn{3}{c}{\textbf{Few-Shot}} \\
\cmidrule{3-8}
& & Rank-1 & mAP & Similarity $\downarrow$
& Rank-1 & mAP & Similarity $\downarrow$ \\
\midrule
1 & \textbf{Baseline}
& -- & -- & --
& 34.44 & 32.57 & -- \\
2 & \textbf{w/o Filtering}
& 49.45 & 45.26 & \textbf{4.75}
& 52.13 & 47.75 & \textbf{5.01} \\
3 & \textbf{Simple Filtering}
& 50.73 & 46.23 & 4.79
& 53.54 & 48.31 & 5.09 \\
4 & \textbf{w/o Template}
& 47.55 & 43.88 & 6.59
& 51.80 & 47.09 & 6.93 \\
5 & \textbf{30 templates}
& 50.67 & 46.31 & 5.46
& 53.35 & 47.93 & 5.59 \\
6 & \textbf{Ours (Full)}
& \textbf{52.89} & \textbf{47.81} & 4.82
& \textbf{55.73} & \textbf{49.72} & 5.03 \\
\bottomrule
\end{tabular}
\caption{Comprehensive ablation study on MLLM filtering and captioning strategies. ``Similarity'' measures stylistic similarity (lower is better, scale 1--10).}
\label{taba1}
\end{table*}

The ablation settings are defined as follows: \textbf{w/o Filtering} removes all MLLM-based quality assessment, retaining all generated images; \textbf{Simple Filtering} replaces our full multi-dimensional evaluation criteria with drastically simplified binary classification prompts, using the following instructions strictly without modification: \emph{\textit{``Prompt: `\{Seed Prompt\}' Evaluate the person image considering Alignment (image-text similarity) and Fidelity (visual quality of the person image). Output only `yes' or `no' as the final overall result.''}} for SPG, and \emph{\textit{``Evaluate Image2 for Fidelity (visual quality of the person image), Consistency (identity and outfit consistency with Image1), and Difference (whether there's a meaningful variation while preserving identity). Output only 'yes' or 'no' based on the overall assessment.''}} for IDPG. \textbf{w/o Template} removes template guidance during captioning, allowing free-form MLLM descriptions; \textbf{30 templates} uses a reduced template set; and \textbf{Ours} denotes the complete TIPS framework with 120 templates and full multi-dimensional filtering, using strict acceptance thresholds where all 10-point scoring dimensions must score $\geq 9$ and all binary criteria must pass.

Our results show that MLLM filtering is essential for ensuring synthetic data quality, yielding more than 3\% Rank-1 improvement in both zero-shot and few-shot settings relative to unfiltered data. Replacing our detailed multi-dimensional filtering with simple binary classification leads to a 2.16\% drop in zero-shot Rank-1, confirming that our stringent filtering criteria effectively constrain MLLM bias and prevent noisy samples from degrading the training set.

To quantify stylistic similarity, we employ Qwen2.5-VL-32B~\cite{qwenvl} with strictly preserved instructions: 
\begin{quote}
Given two sentences, evaluate the stylistic similarity between them. Focus on factors like sentence length, complexity, use of formal or informal language, word choice, and overall flow. Do not focus on the semantic content, but rather on how similar the style and structure are between the two sentences. Provide a score between 1 and 10.
\end{quote}
This evaluator focuses exclusively on stylistic rather than semantic attributes. Scores are averaged over 5000 randomly sampled sentence pairs for each condition, ensuring statistical reliability. Identical image sets are used across captioning variants to isolate the impact of textual changes.

Template-free captioning results in substantially higher stylistic similarity (6.59 in zero-shot), indicating more homogeneous writing patterns that weaken model robustness. Increasing template diversity consistently improves performance, with our 120-template setup achieving the lowest stylistic similarity (4.82) and the highest retrieval accuracy. This result demonstrates that template-guided captioning effectively mitigates MLLM stylistic bias while enhancing linguistic diversity consistent with real-world human annotations.

These experiments vary the filtering rules or description templates within the same pipeline. To isolate the multimodal backbone, we also re-filtered and re-captioned one shared raw pool with the same instructions and matched final pair counts. With IRRA on CUHK, zero-/few-shot R@1 (\%) was 52.07/54.91 for Qwen2.5-VL-7B, 52.89/55.73 for Qwen2.5-VL-32B, and 52.82/55.84 for Qwen3.8-27B. The last model improved the few-shot result slightly and scored slightly lower in zero-shot retrieval.

We manually audited 200 randomly sampled Qwen2.5-VL-32B captions. We found no obvious hallucinations or image mismatches in this sample. Two captions omitted details requested by the templates.

\textbf{Identity Consistency and IP-Adapter Comparison.}
A core challenge in Text-based Person Retrieval (TPR) data synthesis is maintaining strict identity (ID) consistency across diverse generated images. To quantitatively evaluate this, we utilize a pre-trained robust ReID model \cite{solider} to extract visual features and compute the cosine similarity between the generated images of the same identity. We compare our proposed IDPG with a baseline SPG (which generates images independently without explicit ID conditioning) and a popular zero-shot identity preservation method, IP-Adapter, which was fine-tuned on the identical dataset for a fair comparison. 

Table~\ref{tab:id_ablation} compares three expansion settings. SPG samples generated independently from a shared seed prompt have a mean within-identity similarity of 0.886. IDPG reaches 0.919. Under the same CUHK few-shot IRRA evaluation, pairing SPG with OminiControl's reference-only LoRA~\cite{omini} yields R@1 of 54.93 and similarity of 0.903. SPG+IDPG yields 55.73 and 0.919. IDPG combines shared adaptation across both image token streams with difference instructions.

\begin{table}[t]
\centering
\small
\setlength{\tabcolsep}{4pt}
\begin{tabular}{@{}lrrrr@{}}
\toprule
\textbf{Method} & \textbf{FID$\downarrow$} & \textbf{R@1$\uparrow$} & \textbf{mAP$\uparrow$} & \textbf{ID Sim$\uparrow$} \\ \midrule
SPG & \textbf{66.82} & 54.29 & 48.37 & 0.886 \\
SPG + IP-Adapter & 72.65 & 53.91 & 48.10 & 0.879 \\
\textbf{SPG + IDPG} & 68.07 & \textbf{55.73} & \textbf{49.72} & \textbf{0.919} \\ \bottomrule
\end{tabular}
\caption{Ablation on Identity Similarity and Retrieval Performance under the CUHK Few-Shot setting (using IRRA).}
\label{tab:id_ablation}
\end{table}

\textbf{Effectiveness of MLLM Filtering Strategy.}
We evaluate how filtering generated images affects retrieval. Noisy data, particularly images with severe artifacts or text-image misalignment, can heavily disrupt the cross-modal alignment learning process. Table \ref{tab:filter_ablation} ablates the impact of different filtering strategies and scoring thresholds utilizing the MLLM. 

The results clearly indicate that integrating a filtering mechanism is crucial. Compared to the ``w/o Filtering'' baseline, even a ``Simple Filtering'' approach brings noticeable improvements. However, to achieve optimal performance, setting a strict high threshold is necessary. Our adopted stringent criterion (Ours Full, Threshold 9) filters out ambiguous or slightly flawed samples, yielding the best Rank-1 accuracy and mAP in both Zero-Shot and Few-Shot scenarios. Furthermore, to verify the reliability of the MLLM's scoring, we conducted a human calibration study on 200 randomly sampled generated images. The agreement between human evaluators and the MLLM scores achieved a Cohen's $\kappa$ of 0.86, demonstrating that the MLLM serves as a highly reliable and scalable automated filter.

\begin{table}[h]
\centering
\small
\renewcommand{\arraystretch}{1.0}
\begin{tabular}{l|cc|cc}
\toprule
\multirow{2}{*}{\textbf{Settings}} & \multicolumn{2}{c|}{\textbf{Zero-Shot}} & \multicolumn{2}{c}{\textbf{Few-Shot}} \\
& Rank-1 & mAP & Rank-1 & mAP \\ \midrule
w/o Filtering & 49.45 & 45.26 & 52.13 & 47.75 \\
Simple Filtering & 50.73 & 46.23 & 53.54 & 48.31 \\
Threshold 7 & 50.52 & 46.15 & 53.61 & 48.29 \\
Threshold 8 & 52.01 & 47.13 & 55.12 & 49.01 \\
\textbf{Ours (Threshold 9)} & \textbf{52.89} & \textbf{47.81} & \textbf{55.73} & \textbf{49.72} \\ \bottomrule
\end{tabular}
\caption{Ablation of MLLM Filtering Thresholds evaluated on the CUHK dataset using the IRRA baseline.}
\label{tab:filter_ablation}
\end{table}

\textbf{Parametric Resolution Control vs. Bucket-based Training.}
Standard diffusion models typically employ bucket-based training paradigms to handle varying image aspect ratios. However, this approach is suboptimal for TPR tasks, as it is strictly constrained by the 32-pixel grid alignment of mainstream DiT architectures and requires a massive amount of data to adequately populate each resolution bucket. 

Table~\ref{tab:bucket_ablation} compares SPG with bucket-based training using identical training data. SPG learns a size-to-clarity mapping from the native crop dimensions while the output grid stays fixed. This distinction matters when low-clarity examples are common in the target gallery.

\begin{table}[h]
\centering
\small
\begin{tabular}{l|cc|cc}
\toprule
\multirow{2}{*}{\textbf{Method}} & \multicolumn{2}{c|}{\textbf{Zero-Shot}} & \multicolumn{2}{c}{\textbf{Few-Shot}} \\ 
& Rank-1 & mAP & Rank-1 & mAP \\ \midrule
Ours (Bucket-based) & 49.94 & 45.89 & 53.12 & 47.59 \\
\textbf{Ours (SPG)} & \textbf{52.89} & \textbf{47.81} & \textbf{55.73} & \textbf{49.72} \\ \bottomrule
\end{tabular}
\caption{Comparison between standard Bucket-based Training and our proposed SPG (evaluated on CUHK+IRRA).}
\label{tab:bucket_ablation}
\end{table}

\textbf{Cross-Domain Generalization on Diverse Architectures.}
To verify that the robustness introduced by the TIPS framework is architecture-agnostic and not merely overfitting to a specific baseline (e.g., IRRA), we extended our cross-domain generalization evaluations to two other representative TPR architectures: RDE (a cross-modal-free method) and RaSa (a cross-modal interaction method with reranking). 

Table \ref{tab:cross_arch} presents the performance shifts when models are trained on one domain and tested on another (ICFG $\rightarrow$ CUHK, and CUHK $\rightarrow$ ICFG). In all settings, models pre-trained with our fully synthetic TIPS data exhibit substantial and consistent improvements over those trained solely on raw datasets. This comprehensive validation confirms that the semantic richness and domain adaptability of our synthetic data can universally unlock the potential of various TPR paradigms in practical, out-of-distribution scenarios.

\begin{table}[h]
\centering
\small
\renewcommand{\arraystretch}{0.95}
\begin{tabular}{l|l|cc|cc}
\toprule
\multirow{2}{*}{\textbf{Setting}} & \multirow{2}{*}{\textbf{Data}} & \multicolumn{2}{c|}{\textbf{RDE}} & \multicolumn{2}{c}{\textbf{RaSa}} \\ 
 & & Rank-1 & mAP & Rank-1 & mAP \\ \midrule
\multirow{2}{*}{ICFG$\rightarrow$CUHK} & Raw & 39.39 & 35.66 & 50.52 & 44.30 \\
 & \textbf{Ours} & \textbf{44.65} & \textbf{38.85} & \textbf{54.25} & \textbf{47.29} \\ \midrule
\multirow{2}{*}{CUHK$\rightarrow$ICFG} & Raw & 49.60 & 26.11 & 50.33 & 24.79 \\
 & \textbf{Ours} & \textbf{53.01} & \textbf{27.75} & \textbf{54.05} & \textbf{28.49} \\ \bottomrule
\end{tabular}
\caption{Cross-Domain Generalization Evaluation utilizing the RDE and RaSa architectures.}
\label{tab:cross_arch}
\end{table}

\begin{figure*}[!t]

\centering
\small
\includegraphics[width=1\textwidth]{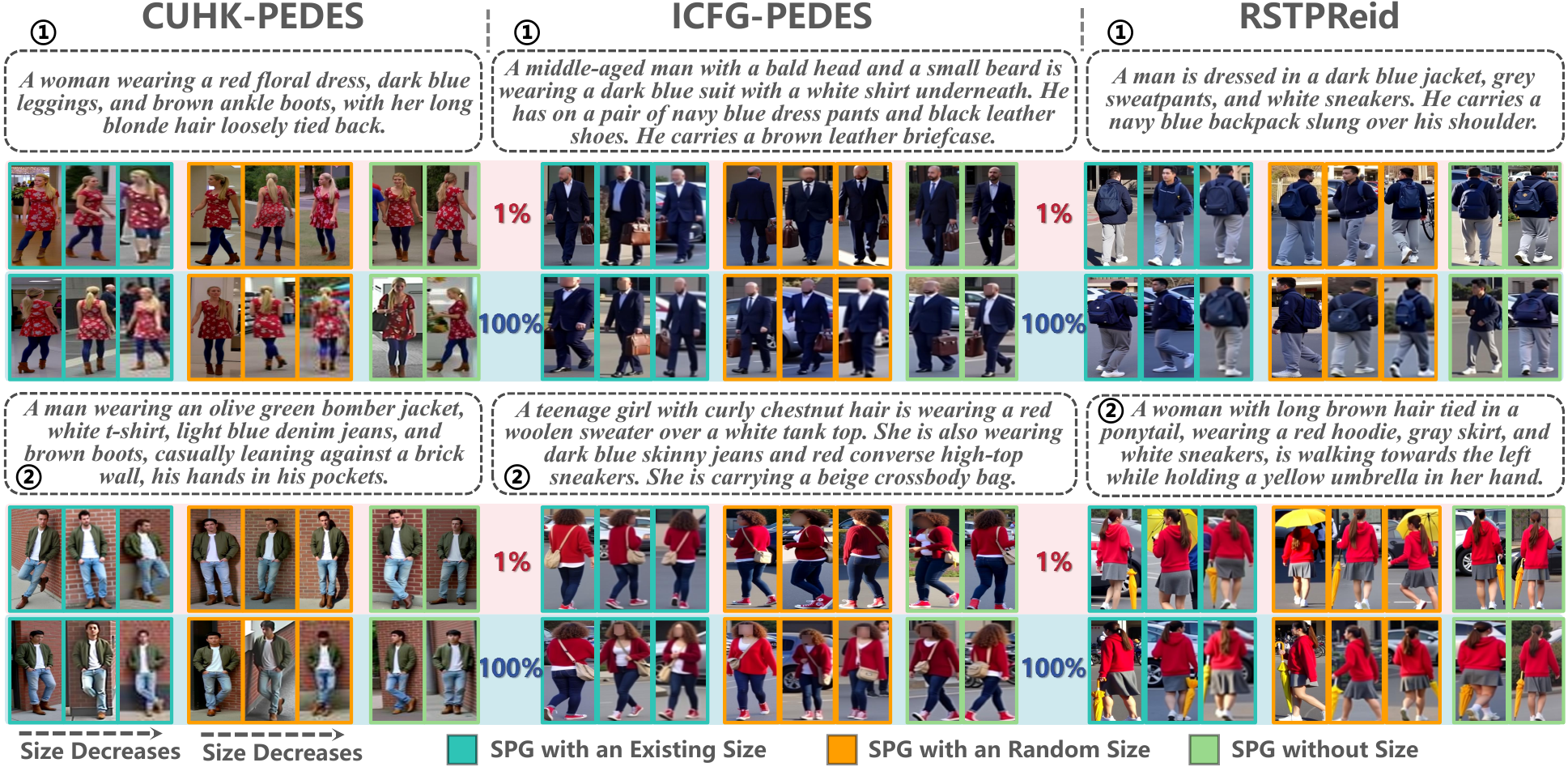}
\caption{Examples generated by SPG using different resolution conditions and textual inputs. Each column presents two sample groups from each dataset. Within each group, the first row shows images generated by the model trained with 1\% of the data, and the second row shows images generated by the model trained with the full dataset. Each case includes three subsets generated with the same textual input but under different resolution conditions, from left to right: a resolution seen during training, a randomly sampled untrained resolution, and no resolution condition.}
\label{figa2}
\end{figure*}

\begin{figure}[!t]

\centering
\small
  \includegraphics[width=1\linewidth]{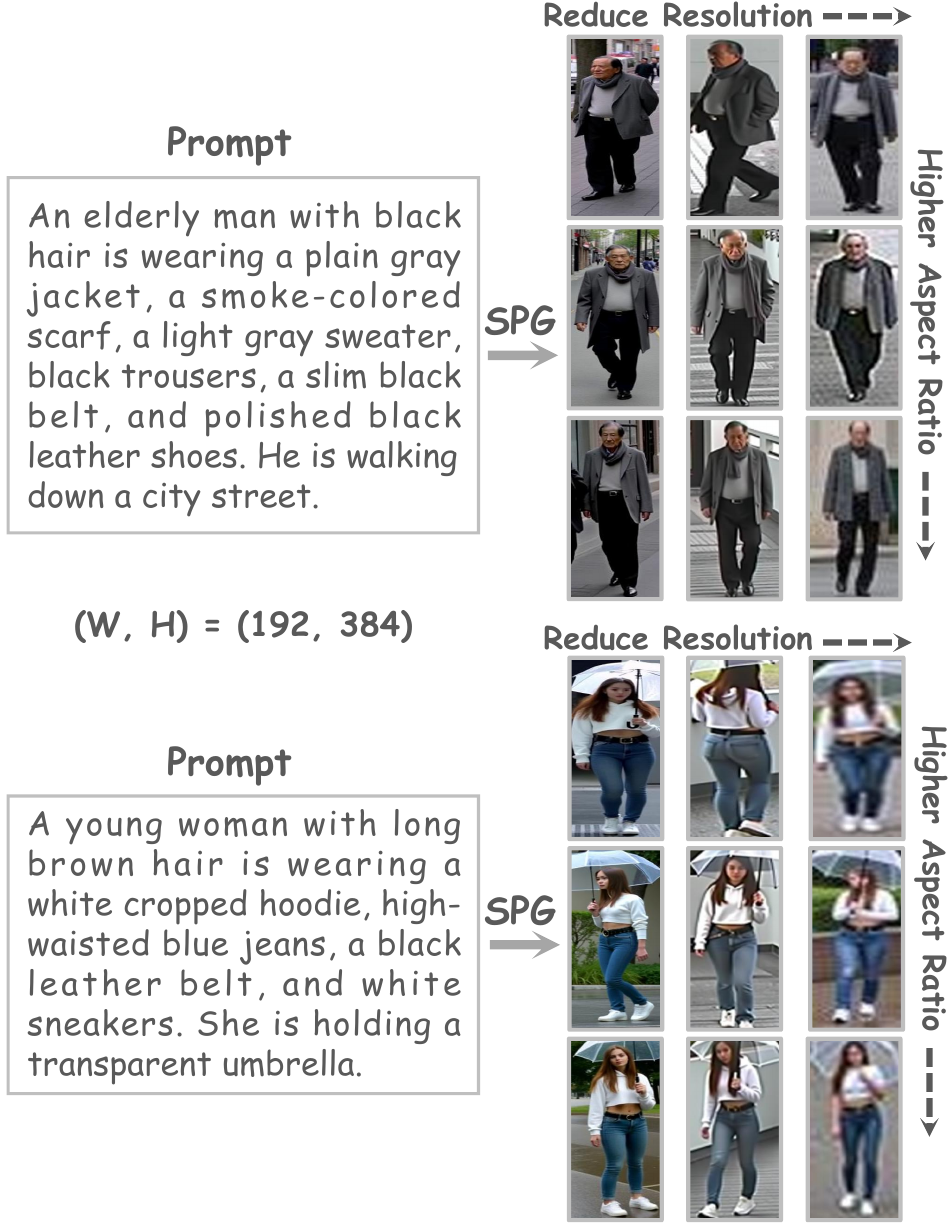}
  \caption{Images generated by SPG with identical prompts but different resolution conditions under a fixed physical resolution setting. Within each group, image clarity decreases from left to right as the resolution lowers, while the aspect ratio increases from top to bottom.}
  \label{figa3}
\end{figure}

\subsection{Matched Generator Comparisons and Data Sensitivity}
\begin{table}[t]
\centering
\begin{tabular}{@{}lrr@{}}
\toprule
Generator & Zero-shot & Few-shot \\
\midrule
No synthetic pre-training & -- & 34.44 \\
Standard LoRA & 48.73 & 51.96 \\
SPG & 50.86 & 54.29 \\
Standard LoRA + IDPG & 51.30 & 54.07 \\
SPG + IDPG & \textbf{52.89} & \textbf{55.73} \\
\bottomrule
\end{tabular}
\caption{Matched generator comparisons using IRRA on CUHK-PEDES. Entries are R@1 (\%).}
\label{tab:app-lora}
\end{table}
Table~\ref{tab:app-lora} compares standard LoRA and SPG with and without identity-preserving expansion. Replacing standard LoRA with SPG improves zero-/few-shot R@1 by 2.13/2.33 percentage points using independent seeds and by 1.59/1.66 points with IDPG held fixed. Adding IDPG to SPG gains 2.03/1.44 points. The full pipeline improves few-shot R@1 by 3.77 points over standard LoRA.

\begin{table}[t]
\centering
\begin{tabular}{@{}lrrr@{}}
\toprule
& \multicolumn{2}{c}{IRRA R@1} & RaSa R@1 \\
Run & Zero-shot & Few-shot & Few-shot \\
\midrule
Original & 52.89 & 55.73 & 60.95 \\
Repeat 1 & 52.34 & 55.61 & 60.73 \\
Repeat 2 & 53.21 & 55.64 & 61.16 \\
\bottomrule
\end{tabular}
\caption{CUHK-PEDES R@1 (\%) across independently sampled identities and random seeds.}
\label{tab:app-seeds}
\end{table}
We repeated the CUHK experiments twice with resampled training identities and new seeds (Table~\ref{tab:app-seeds}). The observed R@1 range is 0.87 points for zero-shot IRRA. In few-shot retrieval, the ranges are 0.12 points for IRRA and 0.43 for RaSa. Three runs characterize the observed variation but give limited information about its distribution.

Doubling the number of external identities used to train the zero-shot generators from 100 to 200, with other settings fixed, raises IRRA R@1 on CUHK, ICFG, and RSTP to 53.13, 33.64, and 49.20, respectively. The gains are 0.24, 0.48, and 0.55 percentage points.

\subsection{Qualitative Results}

\subsubsection{Multi-resolution Generation of SPG}
Figure~\ref{figa2} visually demonstrates how the SPG, trained under different data scales, effectively preserves the inherent characteristics of each dataset while generating multi-resolution images. By examining these images, we observe that synthetic samples (highlighted in blue) accurately reproduce the resolution distributions and stylistic attributes of the original images across various data scenarios. Specifically, the expanded samples from CUHK retain its broad resolution distribution, including very low-resolution images, whereas the ICFG and RSTP datasets maintain their intrinsic clarity characteristics. Under conditions involving resolutions that were not seen during training (highlighted in orange), SPG trained on extensive data still effectively generates results of varying clarity based on different resolution conditions. Conversely, models trained on limited data fail to demonstrate robust zero-shot resolution adaptability, resulting in generated images that inadequately reflect the intended resolution inputs due to insufficient training across a wide range of resolutions. Therefore, within the TIPS framework, to ensure stable resolution control during seed person image generation, resolutions are consistently sampled from a list of resolutions encountered during training. Additionally, in cases without explicit resolution conditions (highlighted in green), generated images default to a preferred degree of blur specific to each model. Moreover, the trained SPG successfully retains inherent dataset-specific attributes, such as the characteristic pixelation of facial regions in the ICFG dataset, allowing rapid expansion of additional images conforming to the original dataset distribution even under low-data scenarios. Figure~\ref{figa3} further illustrates the precise control offered by SPG's resolution conditioning, which accurately modulates image clarity and aspect ratios at fixed physical resolutions.

In particular, the textual inputs shown in Figure~\ref{figa2} are also generated by the LLM under a few-shot scenario. Observations confirm that the generated texts successfully emulate the unique linguistic styles of each dataset, including complete sentence descriptions typical of CUHK and age-prefixed, long-form annotations seen in ICFG. More importantly, the LLM introduces entirely new scenarios and clothing combinations absent from the original data, significantly enhancing data diversity during the seed image generation phase of the TIPS framework. When further combined with IDPG, image filtering, and caption generation, this approach enables the creation of higher-quality and more diverse training data for TPR.

\section{Expanded Data Details}
\label{E}
This section provides a comprehensive analysis and visualization of the data expanded by our TIPS framework, encompassing statistical evaluation of textual diversity, quantitative assessment of visual consistency and variation, and representative visual demonstrations across different experimental settings.

\begin{figure*}[!t]
\centering
\includegraphics[width=1\linewidth]{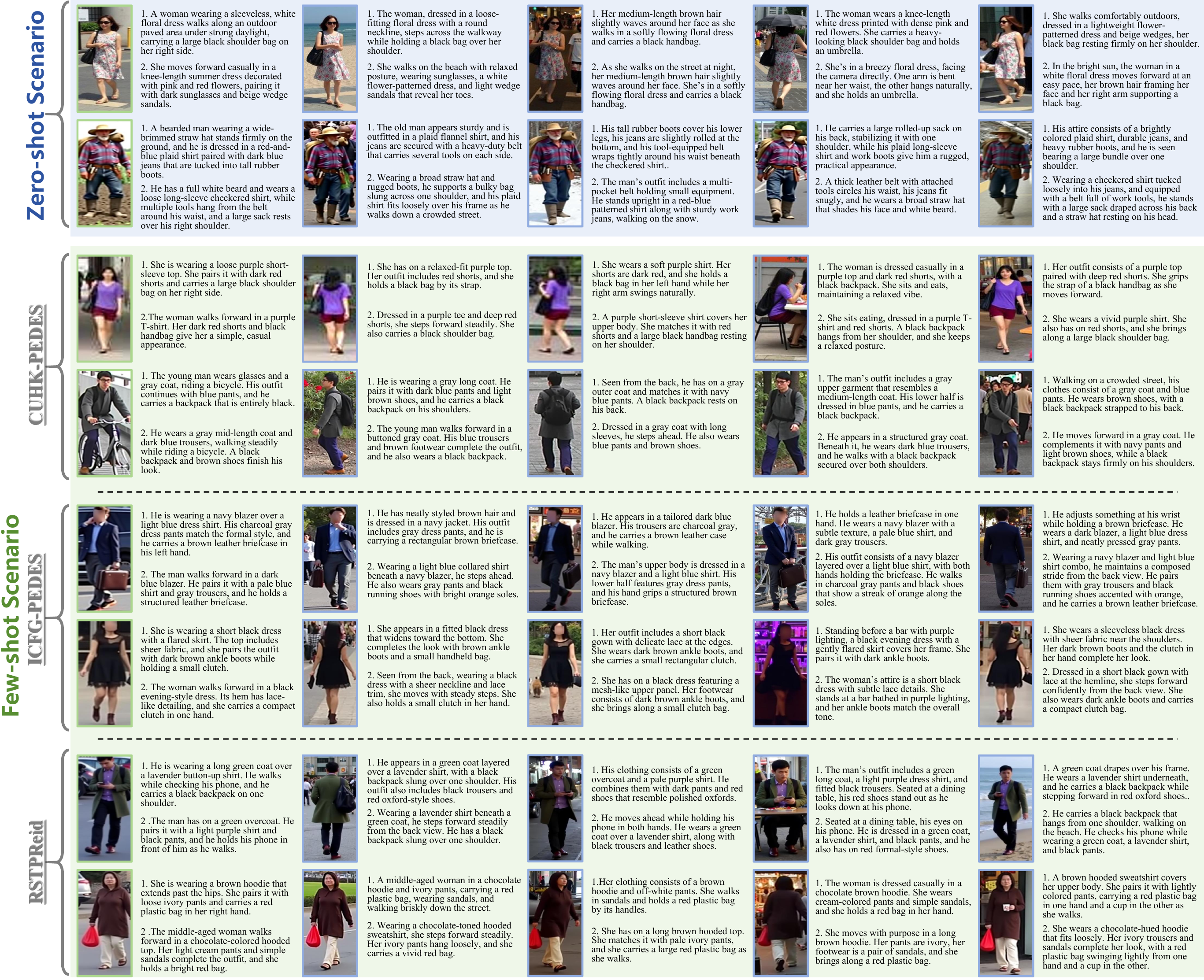}
\caption{Representative examples of the data expanded by the TIPS framework.
Each row corresponds to five images and ten image–text pairs belonging to the same identity. The leftmost image with a green border denotes the seed person image, while the four images to its right with blue borders are person images generated by the IDPG. From top to bottom, the four rows respectively illustrate: (1) typical examples of expanded data in the zero-shot setting, (2) examples of expanded data from the CUHK dataset in the few-shot setting, (3) examples from the ICFG dataset in the few-shot setting, and (4) examples from the RSTP dataset in the few-shot setting.}
\label{figa9}
\end{figure*}

\subsection{Statistical Analysis of Generated Captions}
\label{sec:text_statistics}

Quantitative analysis of the generated captions demonstrates superior linguistic diversity compared with manually annotated TPR datasets. The zero-shot expanded dataset achieves a vocabulary size of 10,432 unique words and an average sentence length of 35.84 words, substantially exceeding the corresponding statistics for CUHK (7,147 words, 23.82 words), ICFG (3,005 words, 35.58 words), and RSTP (2,903 words, 26.53 words). This lexical richness is further reflected in the number of unique words per sentence, with an average of 30.09 for the zero-shot dataset versus 19.07--26.17 in real-world datasets, indicating that our template-guided MLLM captioning produces more diverse textual descriptions than human annotations.

In the few-shot scenario, textual diversity is moderately reduced, with a vocabulary size of 7,768 words and an average sentence length of 30.71 words. This decrease results from the closer distributional alignment between generated seed person images and the target domain, which limits visual variability and consequently reduces lexical diversity in the MLLM-generated captions. Despite this domain-adaptive specialization, the few-shot captions still maintain greater linguistic richness than manually annotated datasets, confirming the robustness and effectiveness of our template-based captioning strategy across diverse application contexts.

\subsection{Quantitative Analysis of Dataset Diversity and Identity Consistency}
\label{sec:diversity_analysis}

We use SOLIDER~\cite{solider} with a Swin-Base backbone~\cite{swin} trained on Market-1501~\cite{market} to compare image embeddings by cosine similarity. Mean within-identity similarity is 0.919 for IDPG, compared with 0.924 and 0.916 for real ICFG and RSTP test images. We also sampled 10{,}000 pairs of generated images with different synthetic identities. Cross-identity similarity averages 0.357, and the ten most similar pairs among those sampled average 0.814. These figures describe separation between synthetic identities. They do not compare outputs with images from generator training.

\begin{table*}[!t]
\small
\centering
\begin{tabular}{c|ccc}
\toprule
\textbf{Data}
& \textbf{Background Similarity $\downarrow$}
& \textbf{Pose Distance $\uparrow$}
& \textbf{Pose Similarity $\downarrow$} \\
\midrule
CUHK (Real)
& 0.915
& \textbf{0.326}
& \textbf{0.701} \\
Ours (Generated)
& \textbf{0.881}
& 0.323
& 0.714 \\
\bottomrule
\end{tabular}
\caption{Quantitative comparison of background and pose diversity between generated and real data. Background similarity is computed using Alpha-CLIP visual encoders on background masks obtained via MediaPipe segmentation; pose metrics are derived from MediaPipe Pose keypoints with center alignment and normalization.}
\label{tab:diversity_metrics}
\end{table*}

For diversity assessment, we employ dedicated computational frameworks to evaluate background and pose variations. Background similarity is measured by first applying MediaPipe~\cite{media} for person segmentation, followed by Alpha-CLIP~\cite{alpha} visual encoders on the isolated background regions, with cosine similarity computed between the embeddings. Pose diversity is evaluated using MediaPipe Pose to extract body keypoints, with two complementary metrics: mean Euclidean distance between normalized keypoints (pose distance) and angular similarity between flattened keypoint vectors (pose similarity).

As shown in Table~\ref{tab:diversity_metrics}, our generated dataset achieves greater background diversity, reflected by a substantially lower similarity score (0.881) compared with real CUHK data (0.915). Pose diversity remains highly comparable to real data, with pose distances of 0.323 (vs.\ 0.326) and pose similarities of 0.714 (vs.\ 0.701), computed over 1,000 randomly sampled identity pairs.

These quantitative findings confirm that our framework avoids repetitive background or pose patterns while maintaining realistic variation essential for robust TPR training. The MLLM filtering stage further reinforces this outcome by explicitly rejecting images lacking sufficient diversity in these dimensions.

\subsection{Visual Demonstration of Expanded Data}
\label{sec:visual_demonstration}

Fig.~\ref{figa9} presents representative examples generated by the TIPS data expansion framework across different experimental scenarios. Visual inspection shows that all generated images maintain high visual fidelity without exhibiting the common artifacts frequently observed in prior pedestrian image generation approaches such as MALS~\cite{aptm}, including facial distortions, disproportionate body structures, or generally unnatural appearances. This improvement is largely attributed to the strict threshold-based filtering enforced by the MLLM.

Moreover, the five images corresponding to each identity display highly reliable identity consistency across the TIPS-generated samples. Key appearance characteristics are well preserved across all images, while visual quality remains comparable to that of real-world datasets. At the same time, these generated images exhibit rich variations in scene context, lighting conditions, poses, and clothing attributes, achieving a level of diversity that matches---if not exceeds---manually annotated TPR datasets in several aspects.

Comparisons between zero-shot and few-shot expanded datasets show that zero-shot generations tend to exhibit greater appearance diversity. This emerges because, in few-shot scenarios, the SPG becomes further aligned to the target domain distribution through training, and the LLM-generated prompts for seed person creation become more target-domain--specific. As a result, the generated images demonstrate stronger stylistic and content alignment with the target domain, leading to slightly reduced overall diversity.

This effect is also reflected in the appearance characteristics produced by the SPG. For example, in the CUHK few-shot setting, the SPG generates seed person images with a wider spectrum of resolutions, including both blurrier and sharper outputs. When the LLM-generated seed prompts do not explicitly specify environmental details, the SPG automatically produces backgrounds that are naturally consistent with dominant target-domain environments---such as academic building surroundings in CUHK and parking-lot environments in ICFG and RSTP. Remarkably, after few-shot training, the SPG even learns to reproduce domain-specific traits, such as the mosaic face occlusion characteristic of ICFG.

During the expansion stage, the IDPG maintains high identity fidelity and facial consistency while simultaneously preserving domain characteristics. It also avoids generating backgrounds or poses overly similar to those in the seed images, thereby preventing pattern repetition and ensuring natural diversity throughout the expanded dataset.

These examples illustrate the appearance variation present in the synthetic sets used for retrieval training.

\section{Ethical Considerations}
\label{F}
The generators train on real pedestrian images from public datasets. Training prompts can contain descriptions of real people. When SPG is prompted with its training descriptions, the mean SOLIDER identity-consistency score is 0.889, compared with 0.919 for IDPG-expanded images. These are comparisons among generated images. Assessing reproduction of training identities requires a separate generated-to-training nearest-neighbor or memorization audit. The reported experiments do not establish privacy preservation. Synthetic images can also be used for impersonation. If we release generated images, we plan to watermark them to identify their synthetic origin.

\fi
\end{document}